# Convergent Additive Manufacturing Enables Multiscale and Multimaterial Printing of Microfluidics and Soft Robotics

*Yuxuan Liao, Joseph McClelland, Xuran Ma, and Yanliang Zhang**

Y. Liao, X. Ma, Y. Zhang
Department of Aerospace and Mechanical Engineering
University of Notre Dame
Notre Dame, IN 46556, USA
E-mail: yzhang45@nd.edu

J. McClelland
Department of Chemical and Biomolecular Engineering
University of Notre Dame
Notre Dame, IN 46556, USA

**Abstract text**

Additive manufacturing (AM) of functional devices increasingly requires the integration of complex 3D architectures, dissimilar materials, microscale features, and embedded functionalities, which is difficult to achieve using any single AM method. Here, we present a convergent additive manufacturing (CAM) strategy that combines aerosol jet printing (AJP) with liquid crystal display (LCD) printing. LCD printing rapidly constructs complex 3D matrices from rigid, elastomeric, and hydrogel materials, while AJP locally deposits high-resolution sacrificial and conductive features. Their coordinated operation enables embedded microfluidic channels as narrow as 15 µm and metal or conductive polymer based electronics within deformable and nonplanar 3D structures. Representative applications in self-calibrating wearable sweat sensing, and sensor-integrated soft robotics demonstrate harmonious integration of fluidic, electronic, sensing, and mechanical functions within printed architectures. By combining rapid 3D matrix fabrication with localized microscale functional patterning, CAM addresses trade-offs among feature size, material diversity, structural complexity, and embedded functionality, providing a versatile manufacturing framework for integrated microfluidic, wearable, and robotic systems.

# 1 Introduction

Additive manufacturing is increasingly expected to enable not only geometric complexity but also the controlled integration of dissimilar materials, embedded transport pathways, and functional components within 3D structures across multiple length scales[1]. Such requirements arise across diverse fields, including microfluidics[2,3], wearable electronics[4], biomedical devices[5], robotics[6,7], energy systems[8], and adaptive structures[9]. Methods such as direct ink writing (DIW)[10,11,12], aerosol jet printing (AJP)[13,14,15], and vat photopolymerization (VP)[16,17,18] provide distinctive advantages in resolution, throughput, material compatibility, and structural complexity. However, no single method readily satisfies all of these requirements to realize multimaterial and multiscale integration. As functional devices evolve from monolithic structures toward integrated systems containing multiple materials, embedded components, and spatially distributed functions, the trade-offs among build scale, spatial resolution, material diversity, and 3D design freedom become increasingly restrictive[19].

Combining complementary additive manufacturing processes provides a route to address these trade-offs[20,21,22,23,24,25]. DIW and VP have been widely paired for multimaterial manufacturing, with VP providing rapid, high-fidelity fabrication of 3D matrices and DIW enabling localized deposition of functional inks for sensing, electrical interconnection, and actuation[26,27,28]. However, DIW-based combinations introduce process and design constraints. Because DIW-printed filaments are often substantially thicker than vat-photopolymerized layers, deposited features can interfere with subsequent layer curing or contact the vat window. Reserved cavities or predefined channels are therefore commonly required to accommodate the printed materials, increasing design complexity and restricting component placement. Stable DIW deposition also requires careful control of the nozzle–surface distance, making the process sensitive to surface topography and alignment. Moreover, DIW feature sizes are typically comparable to the nozzle diameter and often remain at the hundreds-of-micrometers scale, limiting its ability to add features substantially finer than those produced by VP. More recently, AJP has been integrated with extrusion-based printing to deposit sacrificial and functional inks through aerodynamically focused, non-contact printing[29,30]. These hybrid approaches demonstrate the ability of AJP to create microscale features within soft printed matrices. Nevertheless, extrusion-printed matrices remain reliant on filament-by-filament deposition, which constrains fabrication speed, surface quality, and the realization of intricate 3D geometries. Therefore, a strategy that combines the rapid construction of geometrically complex 3D matrices with localized, high-resolution deposition of diverse functional materials is yet to be explored.

Herein we present a convergent additive manufacturing (CAM) framework realized through hybrid AJP–liquid crystal display (LCD) printing to achieve multiscale and multimaterial integration (**Figure 1**). Building on the broader concept of convergent manufacturing, CAM coordinates two highly complementary AM processes within a unified workflow to integrate their distinct resolution, build-rate, material-processing, and structural capabilities. In our implementation, AJP serves as a versatile microscale writing tool for depositing sacrificial and functional materials with sub 10-micron spatial resolution, while LCD printing constructs geometrically complex matrices with 200-micron resolution using materials with mechanical properties ranging from soft hydrogels to rigid polymers. The two methods are coordinated within a hybrid workflow according to the structural and functional requirements of each application. This convergence enables embedded microfluidic channels and conductive components to be incorporated within mechanically diverse 3D matrices, providing multiscale and multimaterial fabrication capabilities that are inaccessible to either method alone. We demonstrate the versatility of this strategy through self-calibrating wearable sweat-sensing platforms, and sensor-integrated soft robotic systems. Together, these demonstrations position hybrid AJP–LCD printing as an extremely versatile CAM technology for multifunctional devices requiring coordinated control over 3D architecture, microscale features, material heterogeneity, and embedded functionality.

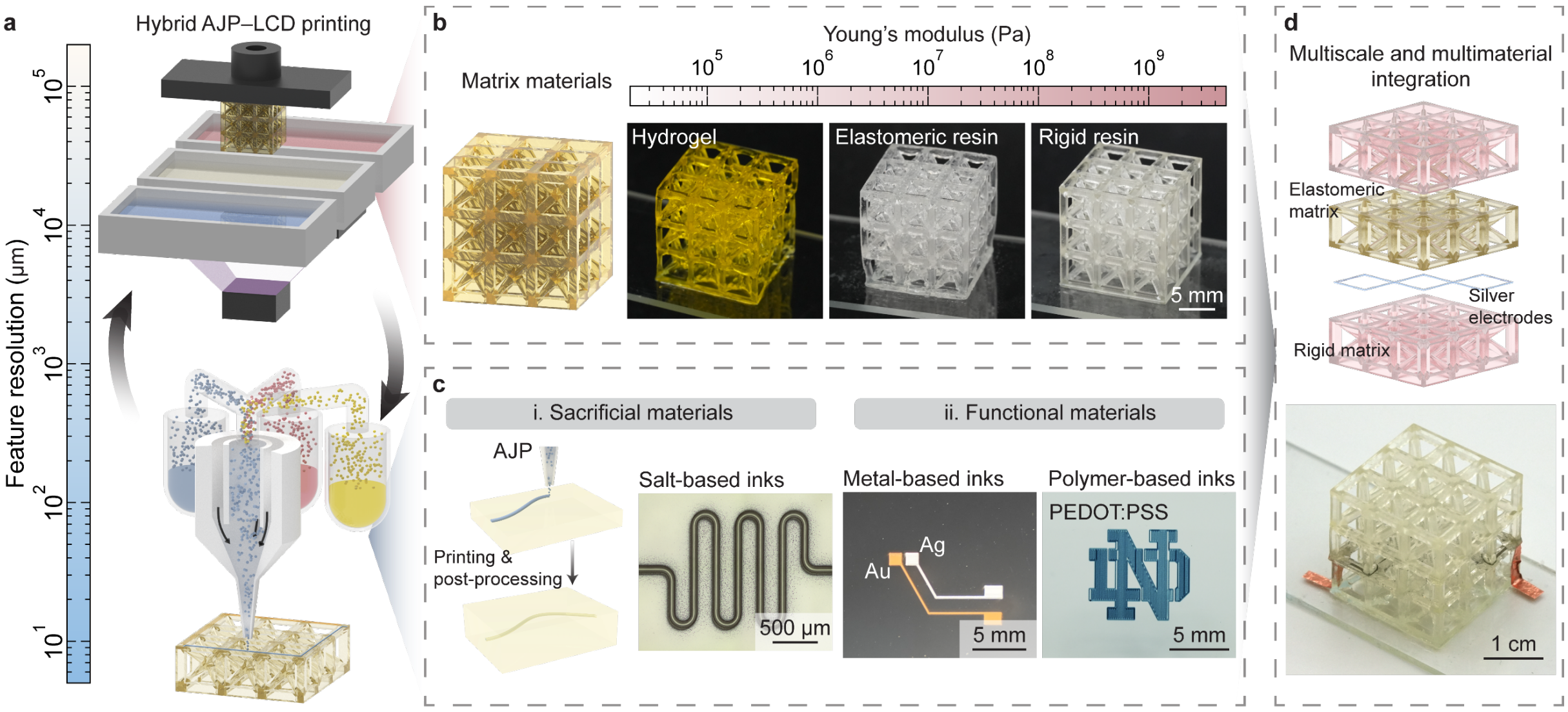

**Figure 1.** CAM through hybrid AJP–LCD printing for multiscale and multimaterial integration. a) Schematic of the hybrid manufacturing strategy, in which LCD-based VP constructs complex 3D matrix and AJP deposits microscale features embedded in the LCD-printed structure. The scale indicates the approximate feature-size ranges accessible by LCD printing, from hundreds of micrometers to tens of centimeters, and AJP, from several to hundreds of micrometers. b) Schematic and images of representative LCD-printed lattice structures from hydrogel, elastomeric, and rigid resins, demonstrating geometrically complex 3D fabrication across mechanically distinct matrix materials. c) Representative AJP-printable material categories. i) Schematic of sacrificial-template deposition and removal for forming embedded microfluidic channels, together with an AJP-printed salt-based serpentine sacrificial template. ii) Conductive patterns produced using metal nanoparticle and polymer inks, including Au and Ag electrodes and a PEDOT:PSS “ND” pattern. d) Schematic and image of a multimaterial lattice integrating rigid and elastomeric layers with embedded AJP-printed Ag electrodes, demonstrating the capabilities of hybrid AJP–LCD printing.

## 2 Results and Discussion

### 2.1 Hybrid AJP–LCD Printing Strategy and Complementary Capabilities

The hybrid AJP–LCD printing strategy integrate two highly complementary fabrication processes to realize multiscale and multimaterial printing (**Figure 1 & Figure S1, Supporting Information**). LCD-based VP rapidly constructs 3D matrices from different photocurable material classes, whereas AJP locally deposits microscale sacrificial or functional materials. Depending on the device architecture, AJP-defined features can be patterned on the surface of or embedded within the LCD-printed matrix to create channels, electrodes, and sensing components. This division of roles combines the structural complexity of LCD printing with the high-resolution, material versatility and functional-patterning capabilities of AJP, enabling the multiscale and multifunctional devices demonstrated in this work.

To demonstrate the material scope of LCD-printed matrices, three representative photocurable materials were selected, including commercial rigid and elastomeric resins and an aqueous hydrogel resin containing 20 wt% poly(ethylene glycol) diacrylate (PEGDA) reported in previous work[31]. Two representative 3D lattice architectures, including body-centered cubic lattice and gyroid, were printed from each material, featuring interconnected structures and internal voids (**Figure 1b & Figure S2, Supporting Information**). All three materials reproduced the designed free-standing lattice architecture, demonstrating the ability of LCD printing to fabricate geometrically complex 3D matrices across a wide range of properties. Mechanical characterization revealed Young’s moduli spanning more than three orders of magnitude, from 0.78 MPa for the hydrogel and 1.82 MPa for the elastomeric resin to 2.01 GPa for the rigid resin (**Figure 2a**). The corresponding stress–strain curves further distinguished their tensile deformation ranges (**Figure 2b**). The elastomeric and hydrogel matrices sustained strains of approximately 169% and 73%, respectively, whereas the rigid resin fractured at approximately 18% strain. Together, these results demonstrate that LCD printing can produce geometrically complex 3D matrices ranging from hydrated and compliant hydrogels to highly deformable elastomers and structurally rigid polymers.

Complementing the matrix-forming capability of LCD printing, AJP was used to deposit removable sacrificial templates and functional patterns with microscale resolution (**Figure 1c**). We first examined sacrificial templating for the fabrication of embedded microfluidic channels and hollow structures. To establish the resolution limit of direct LCD printing, test structures containing 12 channel designs with widths and heights ranging from 150 to 600 µm were fabricated from each matrix material (**Figure S3, Supporting Information**). Under the conditions examined, the minimum reliably open channel widths were approximately 190, 200, and 400 µm in the hydrogel, rigid, and elastomeric matrices, respectively, indicating that direct LCD printing was limited to the hundreds-of-micrometers scale. These resolution limits were likely associated with unintended cure-through beyond the designed channel boundaries. Incomplete removal of the higher-viscosity resin precursor further restricted the formation of ultra-fine channels, particularly in the elastomeric matrix.

AJP-based sacrificial templating was therefore used to access smaller feature sizes. The sacrificial filament was deposited in the desired geometry, encapsulated by subsequent LCD-printed layers, and removed in warm deionized (DI) water to leave an open feature within the matrix. To implement this approach across the three matrix materials, two sacrificial inks were selected according to their compatibility with the corresponding resin precursor used to produce the matrix. Salt-based templates were used with the rigid and elastomeric resins because they remained stable during encapsulation and dissolved rapidly during aqueous post-processing. However, salt filaments could dissolve prematurely in the water-rich PEGDA hydrogel precursor. Gelatin-based templates were therefore used with hydrogel because they retained their geometry integrity during encapsulation and could subsequently be removed under warm aqueous conditions. Conversely, gelatin templates were removed more slowly from the rigid and elastomeric matrices, making salt-based inks more suitable for these materials.

The aerodynamic focusing of AJP enabled substantially finer salt-based sacrificial filaments than the nozzle diameter. For both the 234- and 335-µm nozzles, the filament width decreased with increasing focusing ratio, defined as the ratio of sheath to carrier gas flow rate (**Figure 2c**). Similar focusing behavior and feature widths of several micrometers have been reported for AJP-printed gelatin-based sacrificial inks[30]. Using a salt-based template, a channel as small as 15 µm wide was embedded within a rigid resin matrix, representing more than an order-of-magnitude reduction relative to the minimum channel width achieved by direct LCD printing. The salt-filament thickness also increased approximately linearly with the number of deposited AJP layers (**Figure 2d**), providing a practical means to control the resulting channel height. By maintaining the sacrificial-filament thickness below the LCD layer thickness, the templates could be encapsulated with minimal interference with subsequent layer formation.

Beyond sacrificial templating, AJP was used to introduce conductive features using metal nanoparticle and conductive polymer inks (**Figure 1c & Figure S4, Supporting Information**). Ag and Au electrodes were printed on rigid resin and photonic flash sintered within a few seconds to minimize thermal exposure (**Figure S5, Supporting Information**), as conventional thermal sintering requires temperatures of several hundred degrees Celsius for tens of minutes. No visible deformation or discoloration of the resin substrate was observed after photonic sintering. Poly(3,4-ethylenedioxythiophene):poly(styrenesulfonate) (PEDOT:PSS) was selected as a representative conductive polymer and patterned by AJP to form an “ND” logo. (**Figure 1c**). To assess compatibility with hybrid printing, all three conductive materials were printed on LCD-printed rigid resin substrates, and their electrical performance was evaluated before and after the subsequent LCD-printing step. Because the printed metal-based electrodes were extremely thin and the roughness of the LCD-printed substrates prevented reliable thickness measurements (**Figure S6, Supporting Information**), sheet resistance, rather than bulk conductivity, was used for evaluation. Following LCD printing, the mean relative changes in sheet resistance were 14.3% for Ag, 4.9% for Au, and 2.8% for PEDOT:PSS (**Figure 2e**). These relatively modest changes suggest that the conductive features were only minimally affected by the subsequent LCD-printing process, with the observed variations likely arising in part from slight modifications at the interconnection regions between the printed electrodes and the copper tape, used to connect the embedded electrodes to the external measurement setup, during resin deposition.

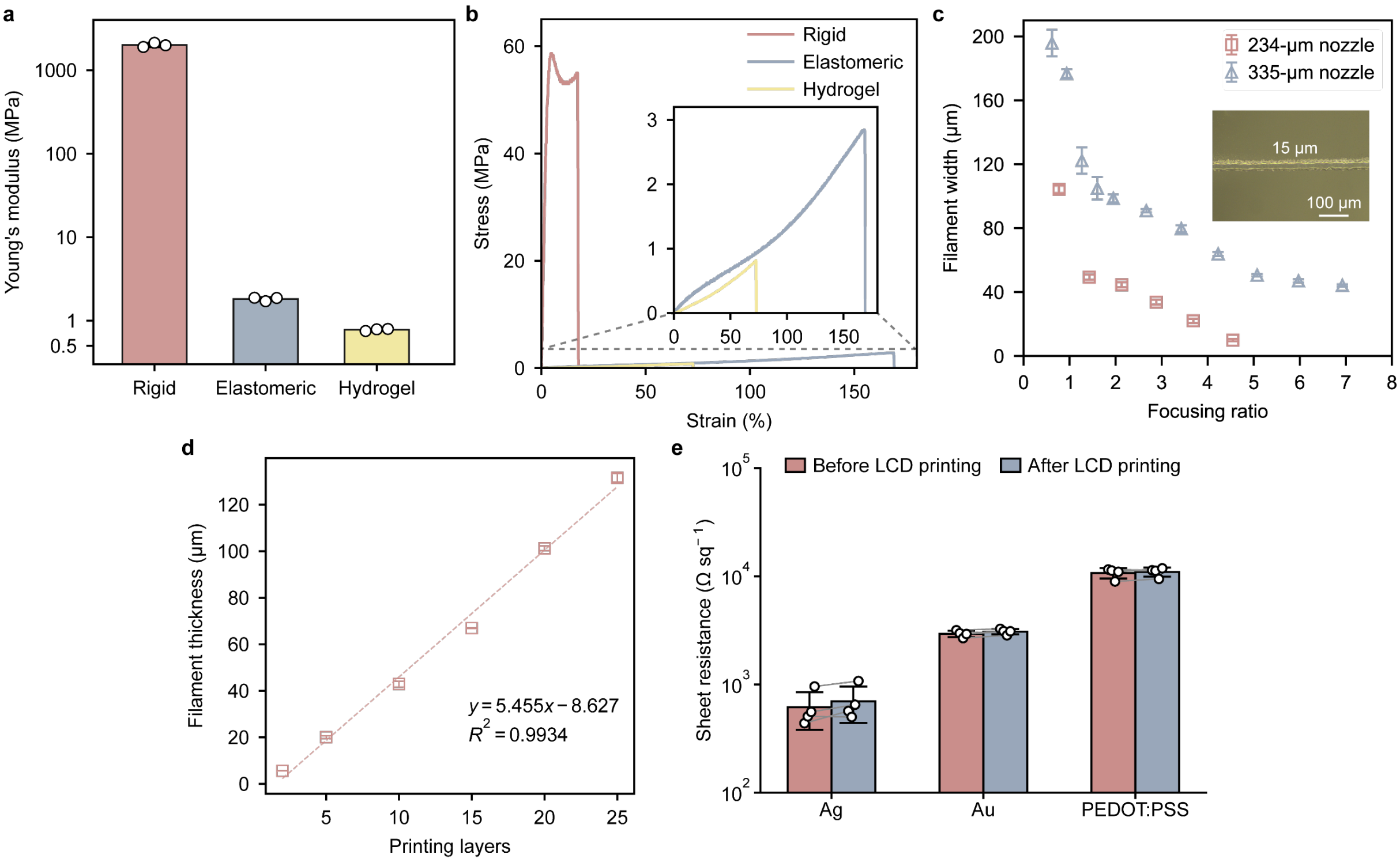

**Figure 2.** Mechanical properties, feature control, and electrical compatibility. a) Young’s moduli of the rigid, elastomeric, and hydrogel matrices. b) Representative stress–strain curves of the three matrix materials. c) Width of AJP-printed salt filaments as a function of focusing ratio using 234- and 335-µm nozzles; inset shows a 15 µm-wide embedded channel. d) Salt-filament thickness as a function of the number of AJP layers. e) Sheet resistance of AJP-printed Ag, Au, and PEDOT:PSS features on rigid resin before and after subsequent LCD printing. Data are presented as mean ± SD with $n = 3$ for (a), $n = 5$ for (c,d), and $n = 4$ for (e). Individual points represent separate samples.

## 2.2 Embedded channels and conductive features in mechanically diverse matrices

Building on the material compatibility and resolution control established above, we next examined the formation of embedded channels within rigid, elastomeric, and hydrogel matrices (**Figure 3a–c**). In the rigid matrix, LCD printing defined two larger primary channels, while an array of AJP-printed salt templates connected them (**Figure 3a**). Following template removal, the LCD-defined channels were approximately 300 µm wide, whereas the AJP-defined connecting channels were approximately 20 µm wide. Perfusion with an aqueous solution containing red food dye confirmed that the resulting channels were open and interconnected. The approximately 15-fold difference in channel width demonstrates multiscale integration relevant to compartmentalized neuronal culture platforms, where larger culture regions are connected by microscale channels to control axonal growth and local microenvironments[32]. This highlights the potential of hybrid printing for fabricating microfluidic systems requiring strongly disparate feature scales.

The strategy was subsequently extended to compliant matrices. In an LCD-printed elastomeric membrane, an AJP-printed salt template was used to form a complex fractal channel network (**Figure 3b**). The dyed solution perfused throughout the network, confirming that the channels remained open after template removal. The membrane could also be wrapped around a human finger while retaining the perfused channel pattern, demonstrating the integration of complex fluidic networks within a deformable matrix. For the water-rich PEGDA hydrogel matrix, a gelatin-based template was used to form a hierarchical channel network (**Figure 3c**). Dye perfusion similarly confirmed the formation and continuity of the embedded channels within the hydrated matrix. Some diffusion of the red dye from the channels into the surrounding hydrogel was also observed, consistent with the porous nature of the hydrogel network. These material-specific sacrificial templates extended embedded-channel formation across rigid, elastomeric, and hydrated hydrogel matrices.

Having established electrical compatibility at the coupon level, we next integrated AJP-printed conductors into the multimaterial lattice architecture (**Figure 1d**). The lattice consisted of rigid top and bottom layers separated by an elastomeric middle layer, with an AJP-printed Ag electrode embedded at the lower rigid–elastomer interface (**Figure 3d**). The Ag electrode was deposited and photonic sintered on the partially printed rigid lattice before the elastomeric and upper rigid layers were printed. The completed electrode exhibited an end-to-end resistance of approximately 64 Ω, confirming electrical continuity after integration (**Figure S7, Supporting Information**). Under compressive loading, the elastomeric middle layer visibly deformed while the rigid layers retained the overall lattice architecture. The complete structure therefore combined electrical continuity with mechanically localized deformation within a multimaterial 3D architecture. This capability could facilitate the future integration of sensing, actuation, and other functional elements within architected metamaterials[33].

Conductive polymer features were subsequently integrated into deformable and nonplanar architectures. A planar serpentine PEDOT:PSS electrode was embedded within an elastomeric membrane and connected to an LED powered at 3 V (**Figure 3e**). The LED remained illuminated when the membrane was twisted and stretched, confirming that the electrode maintained electrical continuity under these deformations (**Movie S1, Supporting Information**). Conductive patterning was further extended to a nonplanar 3D geometry by embedding a helical PEDOT:PSS electrode around a hemispherical feature within an elastomeric matrix (**Figure 3f**). An elastomeric substrate containing a central concave hemispherical feature was first fabricated by LCD printing, followed by conformal AJP deposition of PEDOT:PSS onto the concave surface. Because AJP tolerates variations in nozzle–substrate distance, the nozzle height remained fixed during deposition without requiring z-axis tracking of the curved surface. After deposition, a droplet of elastomeric resin precursor was manually dispensed into the concave feature and cured before LCD printing resumed, thereby preventing air bubbles from becoming trapped during subsequent encapsulation. Collectively, these results establish hybrid AJP–LCD printing as a route to embed perfusable channels and electrically continuous conductors within mechanically diverse, multimaterial, deformable, and nonplanar structures, providing the fabrication basis for the application-specific devices described in the following sections.

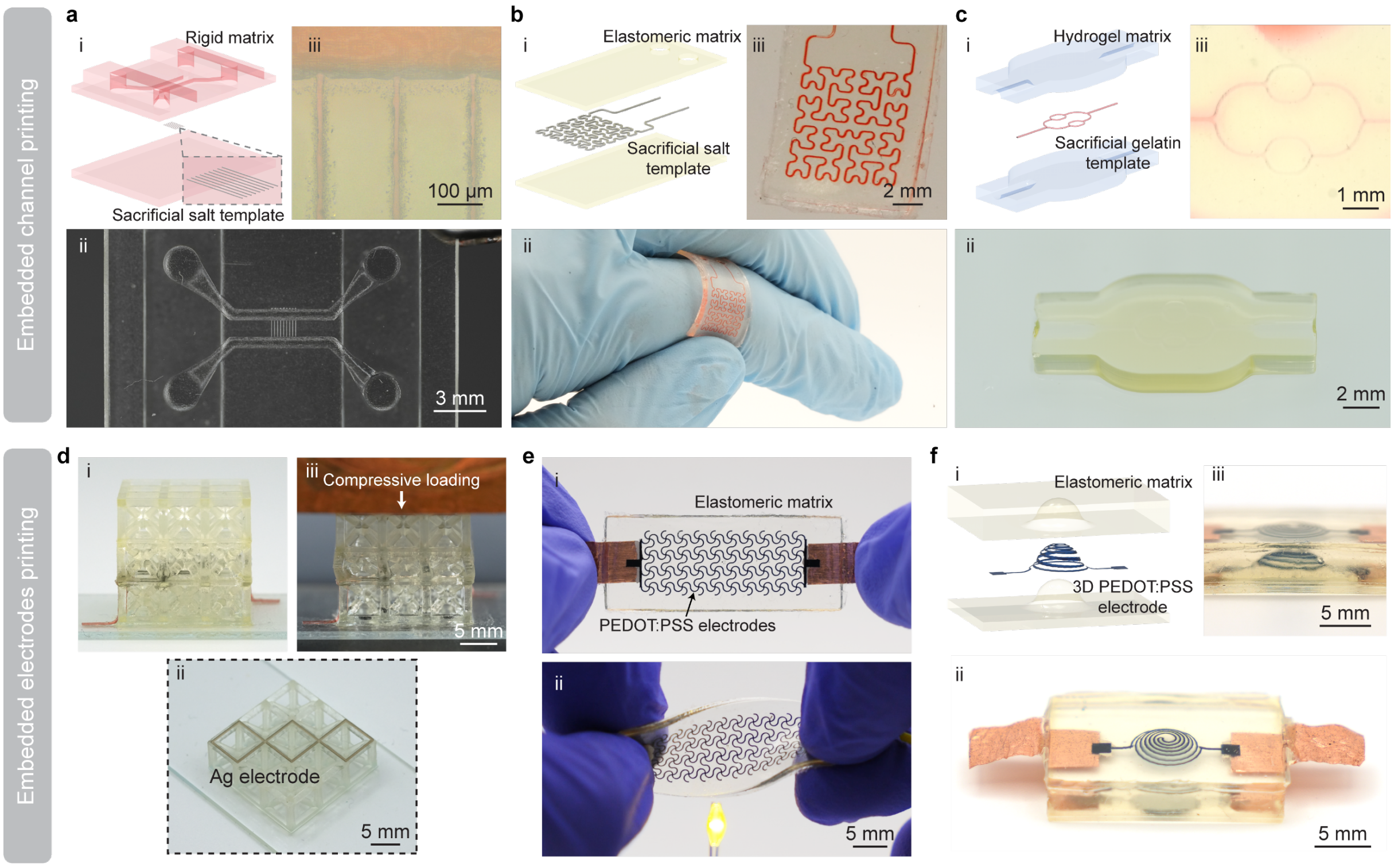

**Figure 3.** Embedded channels and conductive features in mechanically diverse matrices. a) Schematic (i) and image (ii) of an AJP-printed microchannel array connecting two LCD-printed 300-µm channels in a rigid matrix, with a magnified view of the dye-perfused channels (iii). b) Schematic of salt-templated channel formation in an elastomeric matrix (i), image of the membrane wrapped around a finger (ii), and dye-perfused fractal channel network (iii). c) Schematic of gelatin-templated channel formation in a PEGDA hydrogel (i), image of the resulting hydrogel device (ii), and magnified view of the dye-perfused hierarchical channel network (iii). d) Multimaterial lattice containing an AJP-printed Ag electrode, front view of the completed structure (i), Ag electrode deposited on the partially printed rigid lattice (ii), and deformation of the elastomeric middle layer under compressive loading (iii). e) 2D serpentine PEDOT:PSS electrode embedded within an elastomeric membrane in the undeformed state (i) and during deformation while powering an LED (ii). f) Schematic of a helical PEDOT:PSS electrode integrated along a hemispherical feature within an elastomeric matrix (i), with multi-angle views (ii, iii) of the completed device.

## 2.3 Self-calibrating Wearable Sweat Sensors via In Situ Microfluidic Mixing

Microfluidic systems enable precise manipulation of small liquid volumes[34] and support applications ranging from chemical analysis and point-of-care diagnostics[35,36] to wearable biosensing[37,38]. Because their performance depends strongly on channel dimensions and the integration of fluidic and functional components[39], they provide a relevant platform for demonstrating the multiscale and multimaterial capabilities of hybrid AJP–LCD printing.

Here we demonstrate self-calibrating wearable sweat sensors that integrate in situ microfluidic mixing with electrochemical sweat sensing (**Figure 4c**). The channel sizes play an important role in microfluidic mixing performance.

To demonstrate the benefit of AJP-enabled channel miniaturization, serpentine microfluidic mixers with two inlets and one outlet were fabricated using direct LCD printing and the hybrid AJP–LCD strategy (**Figure 4a**). Direct LCD printing produced a mixer with a channel width of approximately 200 µm, whereas an AJP-printed sacrificial template reduced the channel width to about 50 µm. Clear DI water and DI water containing red food dye were introduced through the two inlets at 25 µL $min^{-1}$ per inlet. At the outlet of the 200-µm mixer, the combined flow exhibited a pronounced lateral color gradient, indicating incomplete mixing. By comparison, the outlet of the 50-μm mixer displayed a substantially more uniform color distribution. Computational fluid dynamics (CFD) simulations using the corresponding channel dimensions and experimental flow conditions reproduced these observations. The 200-μm mixer retained a nonuniform transverse concentration profile, whereas the 50-μm mixer produced a nearly uniform outlet concentration, demonstrating the improved mixing enabled by channel miniaturization.

Because the experimental images provided only a qualitative comparison, mixing performance was quantified using CFD simulations of channel widths ranging from 50 to 300 μm at inlet flow rates of 1–50 μL $min^{-1}$ per inlet (**Figure 4b & Figure S8, Supporting Information**). The outlet mixing index, $M$, was calculated following a previously reported definition[2] $M = 1 - \sigma/\sigma_{max}$, where $\sigma$ is the standard deviation of concentration across the outlet cross-section and $\sigma_{max}$ is the corresponding value under the unmixed inlet condition. Accordingly, $M = 0$ indicates no mixing and $M = 1$ indicates complete mixing. The mixing indices of the 100–300 μm channels decreased with increasing flow rate, whereas the 50-μm mixer maintained values near 1 throughout the evaluated range. Because this channel dimension is below the reliable resolution of direct LCD printing, these results connect the resolution provided by AJP sacrificial patterning to improved microfluidic performance.

Building on these microfluidic and conductive-patterning capabilities, we next fabricated a wearable sweat sensor (**Figure 4c, 4d, & Figure S9, Supporting Information**). The device comprised a polyimide (PI) substrate carrying AJP-printed Au and Ag electrodes, an LCD-printed elastomeric layer containing seven 200 μm-wide channels and one sensing chamber, an adhesive layer, and a liner. PI was selected as a flexible but dimensionally stable substrate to limit tensile strain on the metallic electrodes and preserve their electrical performance. AJP-printed salt template defined the 200 μm-channels, whereas the larger sensing chamber was formed directly by LCD printing. After LCD encapsulation, the salt template was removed to form six open channels connecting the inlet to the sensing chamber and one channel connecting the chamber to the outlet. The as-printed electrodes were subsequently functionalized for ion-selective detection, as detailed in the **Methods**. Perfusion with a red-dyed solution confirmed the continuity of the pathway connecting the inlets, sensing chamber, and outlet. During operation, sweat entering the inlets is directed across the functionalized electrodes within the sensing chamber. The completed device could be attached conformally to a human arm, demonstrating its compatibility with wearable placement (**Figure 4e**).

Calibration is a critical but often time-consuming step in electrochemical sensing. To address this challenge, we developed a self-calibrating platform by integrating the microfluidic mixer-based calibration device with the sweat sensor (**Figure 4c**). An analyte standard and a buffer solution were delivered into two mixer inlets through two syringe pumps, and the resulting mixture was delivered directly to the sensor positioned at the outlet. Mechanical clamps maintained alignment between the mixer and sensor during calibration. As shown in **Figure 4f**, the generated sample covered the functionalized electrodes, allowing the open-circuit voltage (OCV) to be measured without manual transfer to a separate testing platform. This design connects the printed microfluidic mixer to generate controlled samples and electrochemical sensing for in situ sensor calibration.

Six $Na^+$ concentrations were generated by mixing a 1 mM sodium chloride (NaCl) buffer and a 200 mM NaCl standard solution at controlled ratios. Twelve independently fabricated sensors exhibited linear relationships between OCV and the logarithm of $Na^+$ concentration, showing a mean sensitivity of 56.3 ± 1.8 mV $dec^{-1}$ (mean ± SD, $n = 12$) with $R^2$ values ranging from 0.973 to 0.999 (**Figure 4g**). Representative OCV traces collected over a 30 s interval at each concentration also showed stable, concentration-dependent signals (**Figure 4h**). These results demonstrate reproducible electrochemical responses among the printed sensors and confirm that the microfluidic mixer can generate controlled samples for their in-situ calibration.

Following calibration, the on-body sensing performance of one representative sensor was evaluated (**Figure S10, Supporting Information**). The wearable sensor was attached to the participant’s forehead during a 25 min exercise session, and the sensor response was recorded after the onset of perspiration. The measured sweat $Na^+$ concentration varied from approximately 20 to 60 mM during the monitoring period, demonstrating the ability of the device to collect sweat and continuously track changes in sweat $Na^+$ concentration. Collectively, this application illustrates how AJP-defined microscale fluidic and sensing features can be embedded within LCD-printed elastomeric structures to support sample mixing, delivery, and electrochemical analysis.

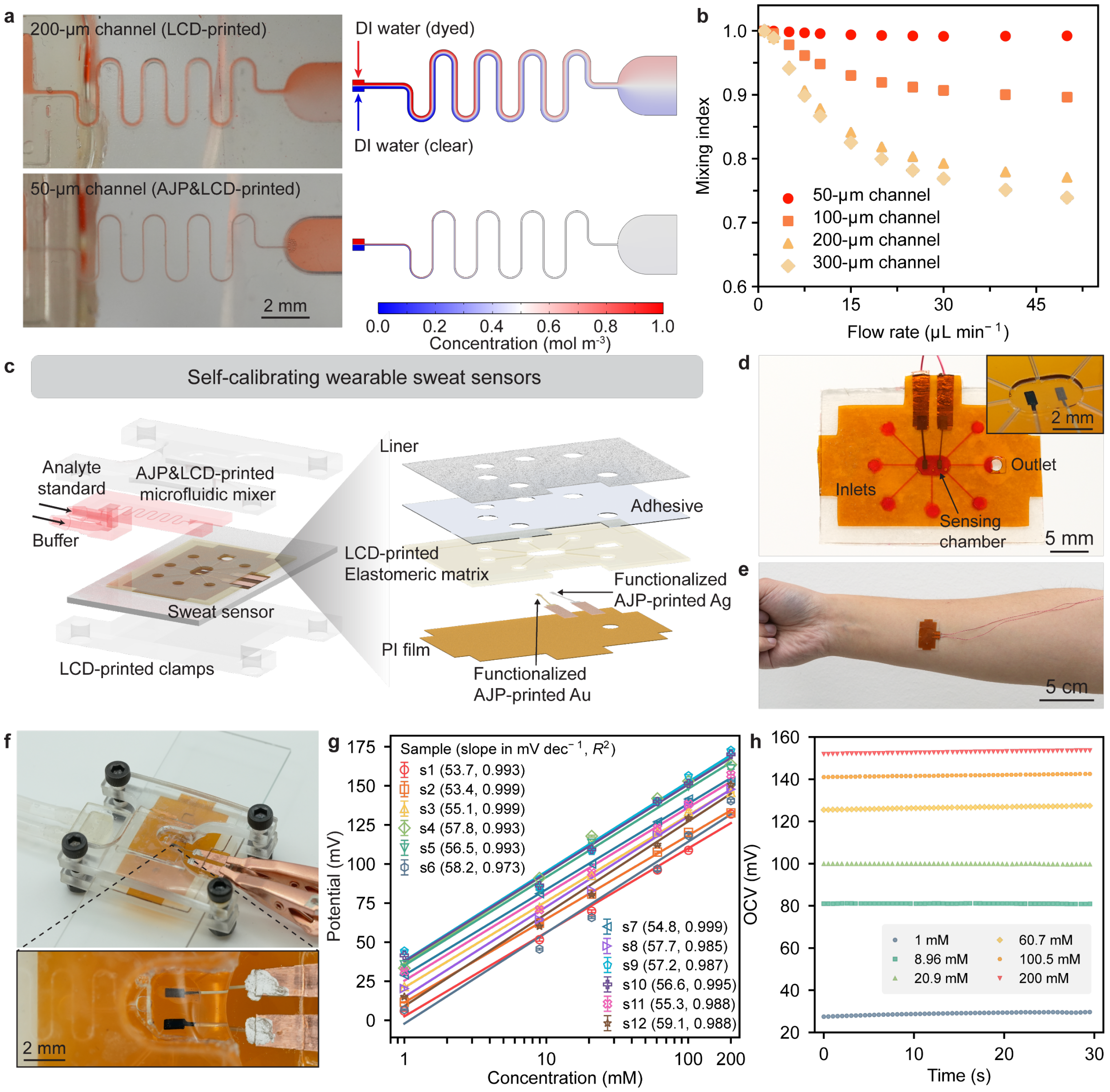

**Figure 4.** Microfluidic mixing and wearable sweat-sensor with in situ calibration. a) Experimental images and CFD simulations of microfluidic mixers containing 200-µm and 50-µm channels. b) Simulated mixing index as a function of inlet flow rate for different channel widths. c) Exploded schematic of self-calibrating wearable sweat sensors. d) Printed sensor and magnified view of the printed electrodes and channels. e) Wearable sensor attached to a human arm. f) Sweat sensor with integrated electrochemical calibration device and magnified view of the sensor at the mixer outlet. g) $Na^+$ calibration curves from twelve printed sensors. h) Representative OCV signals at six $Na^+$ concentrations.

## 2.4 Flexible Sensor-integrated Robotic Systems

Similar to microfluidic devices, integrating sensing with robotic systems is an important step toward embodied intelligence, enabling robots to perceive human inputs and physical interactions with their environment[28,40,41,42]. Toward this goal, we fabricated wearable strain/bending sensors for monitoring human finger motion and soft robotic fingers with embedded contact and temperature sensors using hybrid AJP–LCD printing (**Figure 5a & Figure S11, Supporting Information**). The wearable sensors served as a human–machine interface for controlling the corresponding fingers of a five-fingered robotic hand. Each bending sensor comprised a flexible PI substrate carrying an AJP-printed Au resistive sensing element, an LCD-printed elastomeric encapsulation layer, and two rigid end connectors. The elastomeric layer protected the printed electrode while allowing the sensor to bend with the finger, whereas the rigid connectors secured the device to self-gripping straps worn around the finger. This architecture demonstrates the complementary fabrication roles of the two processes, with AJP patterning the resistive sensing element and LCD printing compliant encapsulation and rigid attachment features.

Two soft robotic fingers with embedded sensors were fabricated using the same hybrid printing strategy. The contact-sensing finger comprised an elastomeric substrate, an AJP-printed single-line spiral PEDOT:PSS electrode serving as a capacitive contact sensor, a rigid strain-limiting layer, and an elastomeric bellows-like actuator. Increasing the internal pressure caused preferential expansion of the bellows against the strain-limiting layer, thereby generating bending. The temperature-sensing finger is comprised of an ultrathin elastomeric adhesion layer, an ultrathin rigid support layer, an AJP-printed Ag resistive temperature sensor, a second rigid layer, and a similar elastomeric bellows-like actuator. The initial elastomeric layer improved adhesion to the glass build plate and prevented detachment of the rigid resin during subsequent fabrication. The five robotic fingers were independently actuated hydraulically by five syringe pumps. Controlling the injected water volume provided stable and adjustable control over the bending curvature of each finger.

Together, the integration of Au, PEDOT:PSS, and Ag across the three sensor designs demonstrates the functional and material versatility of the hybrid printing platform, spanning resistive bending, capacitive contact, and resistive temperature sensing. The three sensors were then characterized individually. The relative resistance change of the wearable Au bending sensor increased monotonically but nonlinearly as the bending curvature increased from 0 to 0.167 $mm^{-1}$, reaching approximately 11% at the maximum curvature (**Figure 5b**). The sensor also maintained a repeatable relative resistance response over 100 consecutive bending cycles, demonstrating stable cyclic sensing performance (**Figure S12, Supporting Information**). The embedded PEDOT:PSS contact sensor exhibited an initial capacitance of approximately 38 pF, which rapidly increased to approximately 41 pF upon contact with human skin and returned to its initial value after release (**Figure 5c**). The embedded Ag temperature sensor exhibited a linear increase in relative resistance change over the evaluated range up to 85 °C, with a sensitivity of 0.0984% $°C^{-1}$ and an $R^2$ of 0.9983 (**Figure 5d**). These characteristic responses provided the sensing basis for motion control, contact detection, and temperature sensing in the subsequent robotic demonstrations. Beyond these three representative sensing modalities, AJP could expand the range of sensing materials and functions integrated within LCD-printed structures, including colorimetric and optically responsive materials[4,43], thereby broadening the potential of CAM for multifunctional robotic systems and other intelligent devices.

The wearable bending sensors were then used to achieve finger-to-finger control of the robotic hand (**Figure 5e, Figure S13, & Movie S2, Supporting Information**). For each finger, the minimum and maximum wearable-sensor outputs were first assigned to the flat and maximum-bending states of the corresponding robotic finger, respectively. These states were associated with minimum and maximum injected water volumes, and intermediate sensor values were converted into syringe-pump inputs using linear interpolation. This simplified mapping allowed the five robotic fingers to be controlled independently. A user performed four representative gestures, including a fully open hand, an “OK” gesture, a “V” gesture, and a closed fist, which were reproduced by the robotic hand. The simultaneously recorded relative resistance change from the thumb, index, middle, ring, and little fingers captured the distinct combinations of finger bending associated with these gestures. This demonstration shows that printed wearable sensors can provide multichannel inputs for gesture-level control of a soft robotic hand. To enable more precise closed-loop control, printed strain sensors could be integrated into the robotic fingers to directly monitor their deformation[44].

Contact sensing was evaluated during a handshake between the user and the robotic hand (**Figure 5f & Movie S3, Supporting Information**). Wearable bending signals controlled the robotic finger motions, while PEDOT:PSS contact sensors embedded in the thumb, middle, ring, and little fingers monitored physical contact with the user’s hand. At the onset of the handshake, the relative capacitance changes of all four sensors increased as contact was progressively established. The signals then approached stable values when the two hands reached full contact and the grasp was maintained. This demonstration shows that wearable motion control can be combined with distributed contact sensing in the soft robotic fingers.

Temperature sensing was demonstrated using the index finger with an embedded Ag sensor (**Figure 5g & Movie S4, Supporting Information**). The robotic hand first grasped an empty cup, after which hot water was added while the grasp was maintained. As the cup wall warmed, the relative resistance change of the embedded sensor increased continuously and approached a stable value as thermal equilibrium was reached. This response was consistent with the positive temperature dependence established during calibration and demonstrated in situ thermal monitoring during object handling. Collectively, these demonstrations show how AJP-printed sensing elements and multimaterial LCD-printed structures can be coordinated to create robotic systems combining wearable motion input, hydraulic actuation, and multimodal sensing.

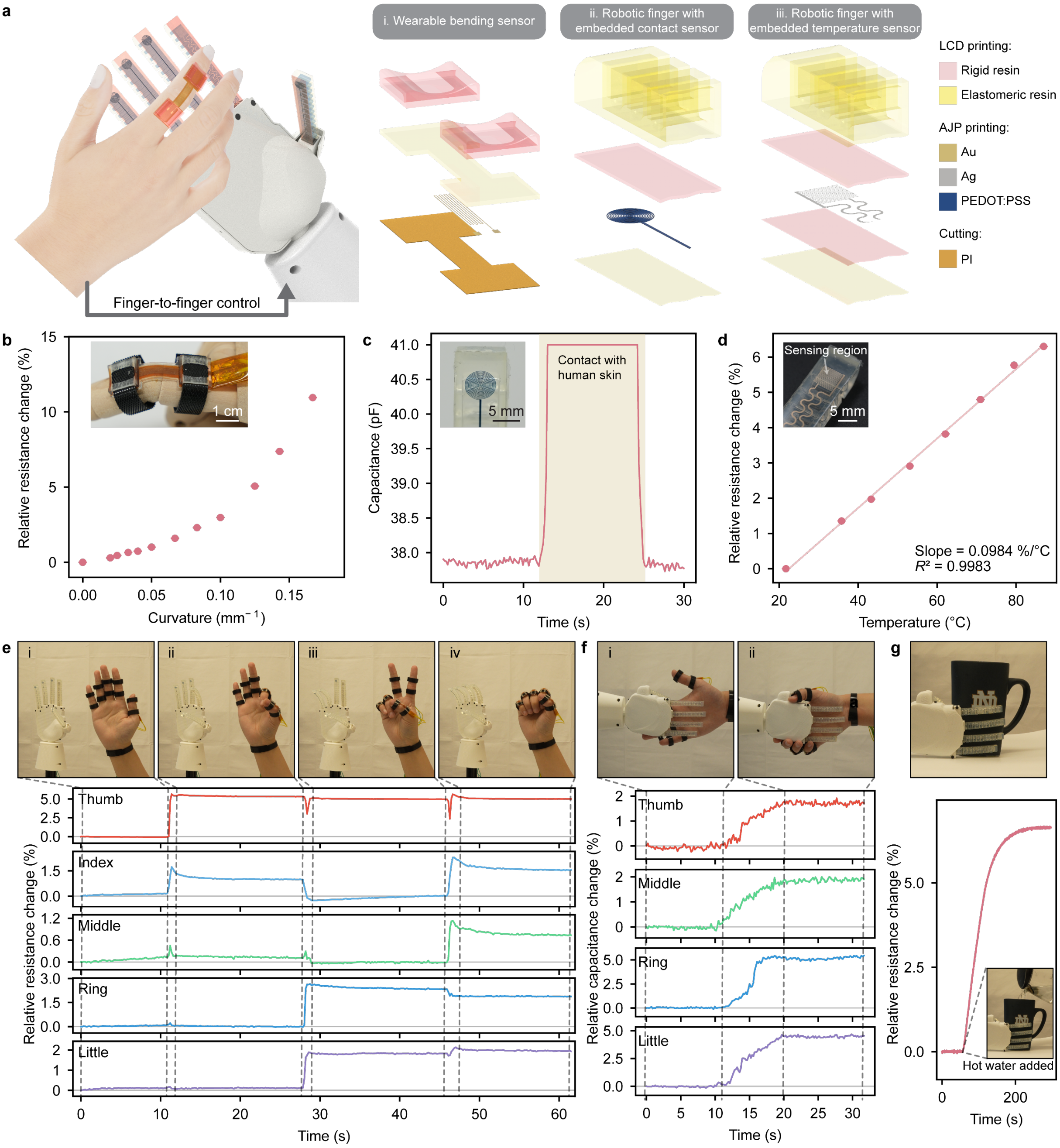

**Figure 5.** Wearable sensing and sensor-integrated soft robotic hand. a) Overall finger-to-finger control system and exploded schematics of the wearable bending sensor, contact-sensing robotic finger, and temperature-sensing robotic finger. b) Response of the wearable Au bending sensor to bending curvature. c) Capacitance response of the embedded PEDOT:PSS sensor during contact with human skin. d) Temperature response of the embedded Ag sensor. e) Finger-to-finger control of the robotic hand during four representative gestures and the corresponding wearable-sensor signals. f) Contact-sensor responses during a handshake between the user and robotic hand. g) Temperature sensing while the robotic hand grasped a cup containing hot water.

## 3 Conclusion

In summary, we developed a CAM strategy through hybrid AJP–LCD printing, combining two processes with complementary capabilities in feature scale, material compatibility, and structural fabrication. LCD printing rapidly constructs complex 3D matrices from a diverse range of rigid, elastomeric, hydrogel resins, whereas AJP introduces localized sacrificial and conductive features at smaller length scales. This integration enabled embedded channels as narrow as approximately 15 µm, and integration of metal and polymer conductors within mechanically diverse matrices. This printing strategy was demonstrated through self-calibrating wearable sweat sensors, soft robotic fingers with integrated contact and temperature sensors, and finger-to-finger control of a robotic hand using printed wearable sensors. Collectively, these demonstrations show that the CAM strategy can support fluid handling and mixing, electrochemical analysis, wearable motion monitoring, robotic actuation, and multimodal sensing. Continued expansion of compatible resins, sacrificial materials, and functional inks may further extend this approach to lab-on-chip systems, personalized wearable diagnostics and therapeutics, soft robotic skins, adaptive actuators, and other multifunctional devices. By connecting rapid 3D matrix fabrication with localized microscale patterning, this work provides a scalable design and manufacturing framework for producing functional devices that cannot be readily achieved using a single additive manufacturing modality.

# 4 Methods

## 4.1 Ink Formulations

Unless otherwise specified, all chemicals were purchased from Sigma–Aldrich and used as received. The materials used for hybrid AJP–LCD printing were categorized as photocurable matrix resins for LCD printing and sacrificial or electrically conductive inks for AJP.

For LCD printing, two commercial photocurable resins, Bio-Med Clear and Elastomer-X (Liqcreate), were used as the rigid and elastomeric matrix materials, respectively, without further modification. The hydrogel resin was prepared based on a previously reported formulation[31] and consisted of 20 wt% PEGDA, 0.5 wt% lithium phenyl-2,4,6-trimethylbenzoylphosphinate as the photoinitiator, and 0.1 wt% tartrazine as the photoabsorber, with DI water as the solvent. The components were mixed until a homogeneous photocurable solution was obtained.

The AJP inks were divided into sacrificial and electrically conductive formulations. The salt-based sacrificial ink was prepared according to previous work[29] and contained 10 wt% NaCl, 5 wt% polyvinylpyrrolidone (molecular weight, 10,000 $g\ mol^{-1}$), and 15 vol% ethylene glycol, with DI water as the solvent. The gelatin-based sacrificial ink was also prepared according to previous work[30] by dissolving 2 wt% type-A gelatin in an aqueous solution containing 5 vol% glycerol. The mixture was heated at 55 °C for 15 h before printing to reduce its viscosity and gel strength.

For electrically conductive printing, a commercial Ag nanoparticle ink containing 50 wt% Ag (JS-A221Ae, NovaCentrix) was diluted with DI water to an Ag concentration of 25 wt%. Subsequently, 1 wt% silicone-based defoamer (Defoamer 105, Five Star Chemicals) was added to reduce foaming during ink preparation and atomization. The Au nanoparticle ink (JG-027UA, NovaCentrix) was used as received without further modification. An aqueous PEDOT:PSS dispersion containing 0.8 wt% solids was similarly used as received.

## 4.2 Hybrid AJP–LCD Printing Workflow

Hybrid AJP–LCD printing was performed by sequentially coordinating AJP with LCD-based VP. A representative fabrication workflow is illustrated in **Figure S1 (Supporting Information)**. A custom-built aerosol jet printer was used for AJP deposition. LCD printing was performed using a modified Photon Mono 4 printer (Anycubic) equipped with a 405-nm UV light source and an in-plane pixel resolution of $17 \times 17\ \mu m^2$. The LCD printer was modified to facilitate sample transfer and alignment between the two printing systems.

3D device models were first designed using computer-aided design software and divided at predetermined integration planes corresponding to the locations of sacrificial or functional features. The complete device was subsequently separated into multiple printing files according to the material, printing method, integration plane, and fabrication sequence. For AJP, the digital patterns were converted into controller-readable motion commands using a custom-developed script. For LCD printing, the 3D models were sliced using CHITUBOX and exported in a format compatible with the modified LCD printer. During fabrication, the generated files were sequentially loaded into the corresponding printers according to the predetermined printing sequence.

To enable reproducible registration between the AJP and LCD systems, custom mounting and alignment fixtures for $25 \times 75$ $mm^2$ glass slides were installed in both printers (**Figure S14**, **Supporting Information**). The glass slides served as single-use printing substrates because of their standardized dimensions, ready availability, and compatibility with both printing processes. When rigid resin or hydrogel was used as the initial LCD-printed matrix material, the glass slides were silane-treated before printing to promote adhesion[45]. This treatment was not required for the elastomeric resin. During transfer between printing methods, the glass slide carrying the partially fabricated structure was removed from one printer and mounted in the corresponding fixture of the other printer. The fixtures constrained the position and orientation of the slide, thereby maintaining alignment between the AJP- and LCD-printed features. Larger glass substrates could also be accommodated by modifying the dimensions of the mounting fixtures.

For LCD printing, at least 80 mL of photocurable resin was loaded into the resin vat. Separate vats were preloaded with the rigid, elastomeric, and hydrogel resins to facilitate rapid material switching during multimaterial fabrication. Resin changes were therefore performed by replacing the complete vat rather than emptying and refilling a single vat. Unless otherwise specified, LCD printing layer thicknesses of 50 or 100 µm were used. The exposure and printing parameters for the different matrix materials are summarized in **Table S1 (Supporting Information)**.

The hybrid fabrication process was initiated by LCD printing of the matrix below the first designated integration plane. The glass slide carrying the partially printed structure was then removed from the LCD printer, and residual uncured resin was removed from the exposed surface using a material-specific procedure. For both the rigid and elastomeric resins, most of the uncured resin was first gently removed using a plastic scraper, followed by washing with isopropyl alcohol for 5 min to remove the remaining resin. The cleaned structures were then exposed to UV light for 3 min, with the rigid-resin structures cured in air and the elastomeric-resin structures cured while immersed in water. For hydrogel structures, residual uncured hydrogel precursor was removed by rinsing the exposed surface with DI water.

After removal of the residual resin, the glass slide was transferred to the AJP system and mounted in the alignment fixture. Sacrificial or electrically conductive inks were deposited onto the exposed LCD-printed surface according to the corresponding device design. The AJP nozzle diameter, sheath and carrier gas flow rates, printing speed, and number of printing passes were selected according to the ink type and required feature dimensions. Most AJP processes were performed at room temperature. Detailed AJP printing parameters for each ink are provided in **Table S2 (Supporting Information)**.

Following AJP deposition, the printed features underwent the required ink-specific post-processing, including drying or photonic sintering. The glass slide containing the partially fabricated structure was then returned to the LCD printer, and the remaining matrix layers were printed to encapsulate the AJP-defined features. When LCD printing was resumed after AJP deposition, the thickness of the first resumed LCD layer was set to exceed the height of the AJP-printed feature. This increased separation prevented the deposited feature from contacting the bottom film of the resin vat during repositioning of the building substrate. Subsequent layers were printed using the original layer thickness. The sequence of LCD printing, surface cleaning,

AJP deposition, and resumed LCD encapsulation was repeated when the device contained multiple integration planes or matrix materials.

After completion of the full printing sequence, residual uncured resin was removed using the same material-specific procedures described above. Structures fabricated from the rigid and elastomeric resins were subsequently post-cured under UV light for 10 min, whereas hydrogel structures were not subjected to this final post-curing treatment. For devices containing sacrificial templates, the completed structures were immersed in or sonicated with warm water (50 °C) to dissolve and remove the sacrificial materials, thereby forming open embedded channels.

## 4.3 Mechanical Testing

To characterize the mechanical properties of the LCD-printable matrix materials, three dog-bone-shaped tensile specimens were fabricated for each of the rigid, elastomeric, and hydrogel resins using the LCD printer. After printing and the corresponding post-processing procedures, the rigid and elastomeric specimens were tested using a tensile testing system (Mark-10) equipped with an FS05-20 load cell. Uniaxial tensile testing was performed at a crosshead speed of 10 mm $min^{-1}$. The hydrogel specimens were immersed in DI water for at least 12 h before testing. The hydrated specimens were then tested while fully immersed in water using a custom-built tensile testing platform, as shown in **Figure S15 (Supporting Information)**. The platform was equipped with a 200-mN load cell (LVS-20GA, Kyowa Electronic Instruments), and the specimens were stretched at a speed of 0.1 mm $s^{-1}$.

## 4.4 Characterization of AJP-printed Filament Dimensions

The dimensions of the AJP-printed filaments were characterized using optical microscopy and 3D optical profilometry. Filament widths were measured from optical micrographs acquired using an optical microscope (CX31, Olympus) with the built-in measurement tool. The surface topography of the printed filaments was characterized using a 3D optical profilometer (NewView 9000, AMETEK). Cross-sectional height profiles were extracted from the measured surface data to determine the filament thickness.

## 4.5 Electrical Connection of Embedded Electrodes

To provide electrical access to AJP-printed electrodes embedded within the LCD-printed matrices, copper tape was attached to the ends of the printed electrode after AJP printing and the required post-processing. Silver paste was applied at the electrode–copper tape junction to improve the mechanical stability and electrical reliability of the connection (**Figure S16, Supporting Information**). The outer portions of the copper tape extended beyond the device boundary and served as contact pads for connection to external measurement or power equipment. During the subsequent LCD-printing process, the printed electrode, silver-paste junctions, and inner portions of the copper tape were encapsulated within the matrix, whereas the outer portions of the copper tape remained exposed. This configuration maintained electrical continuity while protecting the embedded electrode and contact junctions from mechanical disturbance during device handling and operation.

## 4.6 CFD Simulations of Microfluidic Mixing

3D CFD simulations were performed using COMSOL Multiphysics 6.1. The laminar flow and transport of diluted species interfaces were coupled to model fluid flow and solute transport under steady-state conditions. The mixer geometry consisted of two inlets, a serpentine channel, and one outlet. Models with channel widths of 50, 100, 200, and 300 µm were evaluated. For each model, the channel height was set equal to the channel width, while the overall serpentine pattern and all other geometric features were maintained unchanged. Detailed dimensions of the mixer geometry are provided in **Figure S8 (Supporting Information)**.

Both inlet solutions were modeled using the default liquid-water properties from the COMSOL material library. The solute diffusion coefficient was set to $1 \times 10^{-9}$ $m^2$ $s^{-1}$, and solute transport by both diffusion and convection was included. Equal volumetric flow rates were applied at the two inlets. The solute concentrations at the two inlets were set to 0 and 1 mol $m^{-3}$, respectively. The outlet was assigned a static gauge pressure of 0 Pa, and a no-slip boundary condition was applied to all channel walls. To reproduce the experimental comparison, the 50- and 200-µm wide mixers were simulated at a flow rate of 25 µL $min^{-1}$ per inlet. A parametric sweep was subsequently conducted for all four channel sizes using inlet flow rates of 1, 2, 5, 10, 15, 20, 25, 30, 40, and 50 µL $min^{-1}$ per inlet.

Mixing performance was evaluated from the concentration distribution over the outlet boundary. The standard deviation of the outlet concentration, $\sigma$, was calculated from the area-weighted concentration distribution across the outlet cross-section. The completely unmixed reference value, $\sigma_{max}$, was set to 0.5 mol $m^{-3}$, based on the two equal-flow inlet streams with concentrations of 0 and 1 mol $m^{-3}$.

## 4.7 Fabrication and Functionalization of Wearable Sweat Sensors

PI films were cut into the designed sensor geometry using a cutting machine (Cricut Explore 3). Au and Ag nanoparticle electrodes were subsequently deposited onto the PI substrates by AJP and thermally sintered at 330 °C for 45 min. The printed electrodes were then integrated with the LCD-printed elastomeric microfluidic layer containing the sensing chamber and AJP-defined sacrificial channels. After completion of the hybrid printing process, the sacrificial material was dissolved to form an open fluidic pathway connecting the inlets, sensing chamber, and outlet.

The electrodes were functionalized for $Na^+$ sensing following a previously reported procedure[37], with modified processing conditions. Briefly, the functionalization solutions were first prepared. The PEDOT precursor solution was prepared in DI water with 0.01 M 3,4-ethylenedioxythiophene and 0.1 M sodium poly(styrene sulfonate). For the $Na^+$-selective membrane, Na ionophore X (1 wt%), sodium tetrakis[3,5-bis(trifluoromethyl)phenyl]borate (0.55 wt%), poly(vinyl chloride) (33 wt%), and bis(2-ethylhexyl) sebacate (65.45 wt%) were mixed to obtain 100 mg of membrane components and dissolved in 660 µL of tetrahydrofuran. The reference-membrane solution was prepared by dissolving 79.1 mg of poly(vinyl butyral) and 50 mg of NaCl in 1 mL of methanol, followed by the addition of 2 mg of Pluronic F127 and 0.2 mg of multiwalled carbon nanotubes. Following this, a PEDOT:PSS ion-to-electron transduction layer was electrochemically deposited onto the Au electrode at a constant current of 4 µA for 10 min. The Ag electrode was treated with 5 µL of 1 mM $FeCl_3$ for 3 min to form the Ag/AgCl reference electrode. Subsequently, 1.5 µL of the $Na^+$-selective membrane solution and 1.5 µL of the reference-membrane solution were drop-cast onto the corresponding electrodes. The modified sensors were dried for at least 12 h and conditioned in 1 mM NaCl for 1 h before testing.

After sensors calibration, the sensor was prepared for wearable use by laminating a double-sided skin adhesive, cut to the designed geometry, onto the printed device. The adhesive served both as the upper sealing layer of the sensing chamber and as the interface for attaching the completed device to the skin.

## 4.8 Microfluidic Calibration of Wearable Sweat Sensors

The sweat sensors were calibrated using the microfluidic mixer shown in **Figure 4c**. A 1 mM NaCl solution and a 200 mM NaCl standard solution were delivered to the two mixer inlets using two syringe pumps (NE-300-US, New Era Pump Systems). The combined flow rate was maintained at 50 µL $min^{-1}$, while the relative flow rates of the two inlet solutions were adjusted to generate each target concentration.

For each concentration, the pumps were first set to the corresponding flow-rate ratio, and the newly generated solution was delivered through the mixer and across the sensor for 30 s to remove residual solution from the preceding measurement. The pumps were then stopped, and the remaining liquid on the sensor surface was gently removed using absorbent tissue. The pumps were subsequently restarted using the same flow-rate ratio to regenerate the target solution for measurement. The open-circuit voltage was recorded using an electrochemical workstation (Gamry, Interface 1010E). After the sensor response stabilized, a 30-s signal window was collected and used to determine the calibration response. Sensor sensitivity was obtained by linear regression of the open-circuit voltage against the logarithm of $Na^+$ concentration.

## 4.9 Calibration of the Embedded Sensors in the Robotic System

The wearable bending sensors were calibrated using a series of fixtures with predefined curvatures. Each sensor was conformally attached to the corresponding fixture, and its electrical resistance was measured using a digital multimeter after the sensor reached a stable bending state. The relative resistance change was calculated with respect to the resistance measured in the flat state and correlated with the applied curvature.

The embedded capacitive contact sensors were characterized using an Arduino Nano microcontroller connected to a capacitance-to-digital converter (FDC1004). The baseline capacitance was first recorded without external contact. A tester then placed a finger in contact with the sensing region, and the corresponding capacitance response was recorded. The signal change was determined relative to the initial baseline capacitance.

For temperature calibration, the robotic finger containing the embedded Ag resistive temperature sensor was placed on a heating plate together with a commercial thermocouple positioned adjacent to the sensing region. The heating-plate temperature increased stepwise from approximately 23 to 90 °C. After each temperature adjustment, measurements were collected only after the thermocouple reading had stabilized. The thermocouple temperature and the corresponding resistance of the printed sensor were recorded at each temperature. The relative resistance change was calculated using the resistance measured at the initial temperature as the reference and correlated with temperature.

## 4.10 Robotic Hand Actuation and Controlling

Each robotic finger was hydraulically actuated using an independently controlled custom-built syringe pump, as shown in **Figure S13 (Supporting Information)**. Each syringe pump consisted of a 100-mm linear motion stage driven by a stepper motor through a TB6600 motor driver. The five syringe pumps were controlled by an Arduino Nano microcontroller.

For finger-to-finger control, two Arduino Nano microcontrollers were connected to a computer and coordinated using a custom-developed Python program. One microcontroller was used for sensor-signal acquisition, whereas the second controlled the five syringe pumps. The sensor-acquisition system incorporated two 16-bit analog-to-digital converters (ADS1115) for measuring the resistance signals from the wearable bending and temperature sensors and a capacitance-to-digital converter for recording the embedded contact-sensor signals. The corresponding sensor and actuator connection diagrams are provided in **Figure S13&18 (Supporting Information)**.

## Acknowledgements

Y.Z. acknowledges funding support from the National Institutes of Health (grant no. R01EB038366). The authors acknowledge Prof. Tengfei Luo and his research group at the University of Notre Dame for providing access to the tensile testing equipment and Prof. Edward Kinzel and his research group at the University of Notre Dame for providing access to the optical profilometer. The authors also thank Ye Liu, Mujie Wu, Qiang Jiang, & Yangyu Huang for their experimental guidance and technical support.

## Conflicts of Interest

The authors declare no conflicts of interest.

## Data Availability Statement

The data that support the findings of this study are available from the corresponding author upon reasonable request.

## Reference

1. C. Zhu, H. B. Gemeda, E. B. Duoss, and C. M. Spadaccini, “Toward Multiscale, Multimaterial 3D Printing,” *Advanced Materials* 36, no. 34 (2024): 2314204. https://doi.org/10.1002/adma.202314204.
2. R. Su, J. Wen, Q. Su, et al., “3D Printed Self-Supporting Elastomeric Structures for Multifunctional Microfluidics,” *Science Advances* 6, no. 41 (2020): eabc9846. https://doi.org/10.1126/sciadv.abc9846.
3. C.-H. Wu, H. J. H. Ma, P. Baessler, R. K. Balanay, and T. R. Ray, “Skin-Interfaced Microfluidic Systems with Spatially Engineered 3D Fluidics for Sweat Capture and Analysis,” *Science Advances* 9, no. 18 (2023): eadg4272. https://doi.org/10.1126/sciadv.adg4272.
4. K. Song, J. Zhou, C. Wei, et al., “A Printed Microscopic Universal Gradient Interface for Super Stretchable Strain-Insensitive Bioelectronics,” *Advanced Materials* 37, no. 11 (2025): 2414203. https://doi.org/10.1002/adma.202414203.
5. B. Grigoryan, S. J. Paulsen, D. C. Corbett, et al., “Multivascular Networks and Functional Intravascular Topologies within Biocompatible Hydrogels,” *Science* 364, no. 6439 (2019): 458–64. https://doi.org/10.1126/science.aav9750.
6. Y. Zhai, A. De Boer, J. Yan, et al., “Desktop Fabrication of Monolithic Soft Robotic Devices with Embedded Fluidic Control Circuits,” *Science Robotics* 8, no. 79 (2023): eadg3792. https://doi.org/10.1126/scirobotics.adg3792.
7. T. J. K. Buchner, S. Rogler, S. Weirich, et al., “Vision-Controlled Jetting for Composite Systems and Robots,” *Nature* 623, no. 7987 (2023): 522–30. https://doi.org/10.1038/s41586-023-06684-3.
8. J. Son, H. Kim, Y. Choi, and H. Lee, “3D Printed Energy Devices: Generation, Conversion, and Storage,” *Microsystems & Nanoengineering* 10, no. 1 (2024): 93. https://doi.org/10.1038/s41378-024-00708-2.
9. A. Sydney Gladman, E. A. Matsumoto, R. G. Nuzzo, L. Mahadevan, and J. A. Lewis, “Biomimetic 4D Printing,” *Nature Materials* 15, no. 4 (2016): 413–18. https://doi.org/10.1038/nmat4544.
10. M. Wehner, R. L. Truby, D. J. Fitzgerald, et al., “An Integrated Design and Fabrication Strategy for Entirely Soft, Autonomous Robots,” *Nature* 536, no. 7617 (2016): 451–55. https://doi.org/10.1038/nature19100.
11. M. a. S. R. Saadi, A. Maguire, N. T. Pottackal, et al., “Direct Ink Writing: A 3D Printing Technology for Diverse Materials,” *Advanced Materials* 34, no. 28 (2022): 2108855. https://doi.org/10.1002/adma.202108855.
12. Y. Kim, H. Yuk, R. Zhao, S. A. Chester, and X. Zhao, “Printing Ferromagnetic Domains for Untethered Fast-Transforming Soft Materials,” *Nature* 558, no. 7709 (2018): 274–79. https://doi.org/10.1038/s41586-018-0185-0.

13. H. Zhao, P. Viviani, Q. Zhao, et al., “Recent Advances in Aerosol Jet Printing: Process, Inks and Flexible Electronic Applications,” *Soft Science* 6, no. 3 (2026): N/A-N/A. https://doi.org/10.20517/ss.2026.53.
14. M. Zeng, Y. Du, Q. Jiang, et al., “High-Throughput Printing of Combinatorial Materials from Aerosols,” *Nature* 617, no. 7960 (2023): 292–98. https://doi.org/10.1038/s41586-023-05898-9.
15. Md. A. Ali, C. Hu, S. Jahan, et al., “Sensing of COVID-19 Antibodies in Seconds via Aerosol Jet Nanoprinted Reduced-Graphene-Oxide-Coated 3D Electrodes,” *Advanced Materials* 33, no. 7 (2021): 2006647. https://doi.org/10.1002/adma.202006647.
16. R. Levato, O. Dudaryeva, C. E. Garciamendez-Mijares, et al., “Light-Based Vat-Polymerization Bioprinting,” *Nature Reviews Methods Primers* 3, no. 1 (2023): 47. https://doi.org/10.1038/s43586-023-00231-0.
17. Q. Ge, Z. Chen, J. Cheng, et al., “3D Printing of Highly Stretchable Hydrogel with Diverse UV Curable Polymers,” *Science Advances* 7, no. 2 (2021): eaba4261. https://doi.org/10.1126/sciadv.aba4261.
18. B. E. Kelly, I. Bhattacharya, H. Heidari, M. Shusteff, C. M. Spadaccini, and H. K. Taylor, “Volumetric Additive Manufacturing via Tomographic Reconstruction,” *Science* 363, no. 6431 (2019): 1075–79. https://doi.org/10.1126/science.aau7114.
19. J. Mueller, “The Resolution–Throughput Conflict In Material Extrusion Additive Manufacturing,” *Advanced Materials* 38, no. 36 (2026): e73039. https://doi.org/10.1002/adma.73039.
20. D. J. Roach, C. M. Hamel, C. K. Dunn, M. V. Johnson, X. Kuang, and H. J. Qi, “The M4 3D Printer: A Multi-Material Multi-Method Additive Manufacturing Platform for Future 3D Printed Structures,” *Additive Manufacturing* 29 (2019): 100819. https://doi.org/10.1016/j.addma.2019.100819.
21. Z. Khan, P. Koltay, R. Zengerle, S. Kartmann, and Z. Shu, “One-Stop Hybrid Printing of Bulk Metal and Polymer for 3D Electronics,” *Advanced Engineering Materials* 26, no. 3 (2024): 2300922. https://doi.org/10.1002/adem.202300922.
22. J. Jin, F. Zhang, Y. Yang, et al., “Hybrid Multimaterial 3D Printing Using Photocuring-While-Dispensing,” *Small* 19, no. 50 (2023): 2302405. https://doi.org/10.1002/smll.202302405.
23. Y. Yoon, Y. Xu, and Y. Chen, “Hierarchical Porous Structure Fabrication Via Hybrid Stereolithography and Inkjet Printing With Sacrificial Liquid,” *Journal of Manufacturing Science and Engineering* 145, no. 011010 (2022). https://doi.org/10.1115/1.4055893.
24. A. Joe Lopes, E. MacDonald, and R. B. Wicker, “Integrating Stereolithography and Direct Print Technologies for 3D Structural Electronics Fabrication,” *Rapid Prototyping Journal* 18, no. 2 (2012): 129–43. https://doi.org/10.1108/13552541211212113.
25. S. Tisato, G. Vera, Q. Song, N. Nekoonam, and D. Helmer, “Additive Manufacturing of Multi-Material and Hollow Structures by Embedded Extrusion-Volumetric Printing,” *Nature Communications* 16, no. 1 (2025): 6730. https://doi.org/10.1038/s41467-025-62057-6.
26. X. Peng, S. Wu, X. Sun, et al., “4D Printing of Freestanding Liquid Crystal Elastomers via Hybrid Additive Manufacturing,” *Advanced Materials* 34, no. 39 (2022): 2204890. https://doi.org/10.1002/adma.202204890.
27. X. Peng, X. Kuang, D. J. Roach, et al., “Integrating Digital Light Processing with Direct Ink Writing for Hybrid 3D Printing of Functional Structures and Devices,” *Additive Manufacturing* 40 (2021): 101911. https://doi.org/10.1016/j.addma.2021.101911.
28. Z. Zhu, D. Wang, M. Zhang, et al., “Multimaterial 3D Printed Soft Robots with Embedded Actuation and Sensing,” *Science Advances* 11, no. 51 (2025): eadz2928. https://doi.org/10.1126/sciadv.adz2928.

29. Y. Du, J. Reitemeier, Q. Jiang, M. O. Bappy, P. W. Bohn, and Y. Zhang, “Hybrid Printing of Fully Integrated Microfluidic Devices for Biosensing,” *Small* 20, no. 5 (2024): 2304966. https://doi.org/10.1002/smll.202304966.
30. Y. Liao, S. Gallegos-Martínez, X. Kuang, Y. Du, Y. S. Zhang, and Y. Zhang, “Hybrid Bioprinting of Hierarchical Vascular Networks at Capillary-Scale Resolution,” *Nature Chemical Engineering* 3, no. 6 (2026): 328–39. https://doi.org/10.1038/s44286-026-00396-x.
31. A. P. Dhand, M. A. Juarros, T. G. Martin, et al., “Digital Light Processing 3D Printing Enables Versatile Fabrication of Human Engineered Heart Tissues,” *Cell Biomaterials* (2026): 100405. https://doi.org/10.1016/j.celbio.2026.100405.
32. A. M. Taylor, M. Blurton-Jones, S. W. Rhee, D. H. Cribbs, C. W. Cotman, and N. L. Jeon, “A Microfluidic Culture Platform for CNS Axonal Injury, Regeneration and Transport,” *Nature Methods* 2, no. 8 (2005): 599–605. https://doi.org/10.1038/nmeth777.
33. H. Cui, D. Yao, R. Hensleigh, et al., “Design and Printing of Proprioceptive Three-Dimensional Architected Robotic Metamaterials,” *Science* 376, no. 6599 (2022): 1287–93. https://doi.org/10.1126/science.abn0090.
34. G. M. Whitesides, “The Origins and the Future of Microfluidics,” *Nature* 442, no. 7101 (2006): 368–73. https://doi.org/10.1038/nature05058.
35. A. J. deMello, “Control and Detection of Chemical Reactions in Microfluidic Systems,” *Nature* 442, no. 7101 (2006): 394–402. https://doi.org/10.1038/nature05062.
36. P. Yager, T. Edwards, E. Fu, et al., “Microfluidic Diagnostic Technologies for Global Public Health,” *Nature* 442, no. 7101 (2006): 412–18. https://doi.org/10.1038/nature05064.
37. W. Gao, S. Emaminejad, H. Y. Y. Nyein, et al., “Fully Integrated Wearable Sensor Arrays for Multiplexed in Situ Perspiration Analysis,” *Nature* 529, no. 7587 (2016): 509–14. https://doi.org/10.1038/nature16521.
38. J. Min, J. Tu, C. Xu, et al., “Skin-Interfaced Wearable Sweat Sensors for Precision Medicine,” *Chemical Reviews* 123, no. 8 (2023): 5049–5138. https://doi.org/10.1021/acs.chemrev.2c00823.
39. P. N. Nge, C. I. Rogers, and A. T. Woolley, “Advances in Microfluidic Materials, Functions, Integration, and Applications,” *Chemical Reviews* 113, no. 4 (2013): 2550–83. https://doi.org/10.1021/cr300337x.
40. Y. Yu, J. Li, S. A. Solomon, et al., “All-Printed Soft Human-Machine Interface for Robotic Physicochemical Sensing,” *Science Robotics* 7, no. 67 (2022): eabn0495. https://doi.org/10.1126/scirobotics.abn0495.
41. B. Shih, D. Shah, J. Li, et al., “Electronic Skins and Machine Learning for Intelligent Soft Robots,” *Science Robotics* 5, no. 41 (2020): eaaz9239. https://doi.org/10.1126/scirobotics.aaz9239.
42. H. Zhao, K. O’Brien, S. Li, and R. F. Shepherd, “Optoelectronically Innervated Soft Prosthetic Hand via Stretchable Optical Waveguides,” *Science Robotics* 1, no. 1 (2016): eaai7529. https://doi.org/10.1126/scirobotics.aai7529.
43. S. Li, K. Song, Y. Liao, et al., “Aerosol-Based Combinatorial Printing of Cholesteric Liquid Crystal Elastomers with Tunable and Pixelated Structural Colors,” *Matter* 9, no. 2 (2026). https://doi.org/10.1016/j.matt.2025.102495.
44. R. L. Truby, M. Wehner, A. K. Grosskopf, et al., “Soft Somatosensitive Actuators via Embedded 3D Printing,” *Advanced Materials* 30, no. 15 (2018): 1706383. https://doi.org/10.1002/adma.201706383.
45. M. Neubauer, M. McGlennen, S. Thomas, and S. Warnat, “3D Printing on Glass for Direct Sensor Integration,” *Engineering Research Express* 1, no. 2 (2019): 025051. https://doi.org/10.1088/2631-8695/ab5e9f.

# Supporting Information

## Convergent Additive Manufacturing Enables Multiscale and Multimaterial Printing of Microfluidics and Soft Robotics

*Yuxuan Liao, Joseph McClelland, Xuran Ma, and Yanliang Zhang**

Y. Liao, X. Ma, Y. Zhang
Department of Aerospace and Mechanical Engineering
University of Notre Dame
Notre Dame, IN 46556, USA
E-mail: yzhang45@nd.edu

J. McClelland
Department of Chemical and Biomolecular Engineering
University of Notre Dame
Notre Dame, IN 46556, USA

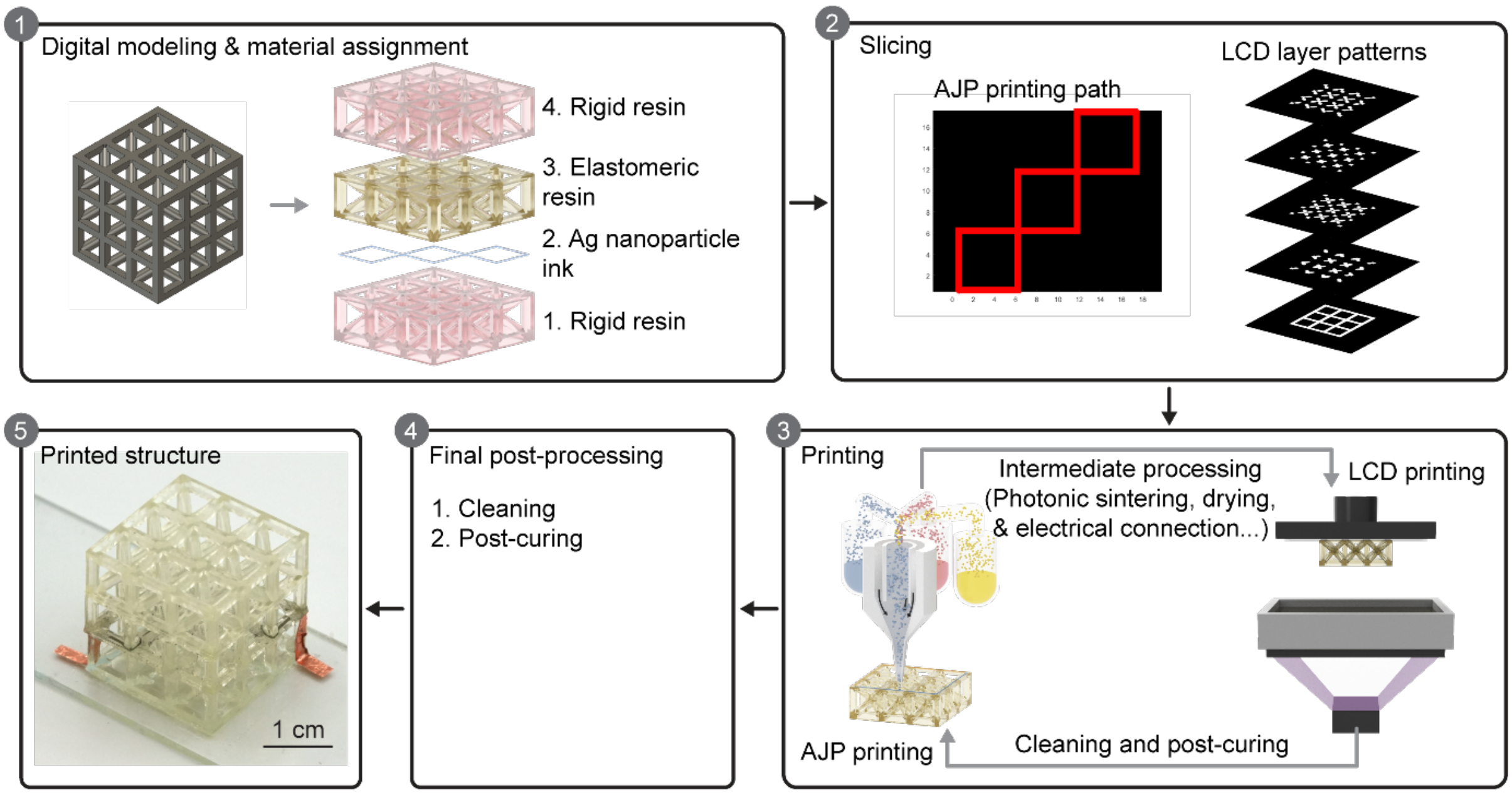

**Figure S1. Representative workflow for hybrid AJP–LCD printing of a multimaterial lattice with embedded Ag electrodes.** The workflow includes (1) digital modeling and assignment of rigid resin, Ag nanoparticle ink, and elastomeric resin to the corresponding regions; (2) generation of the AJP printing path and sliced LCD layer patterns; (3) hybrid fabrication through coordinated LCD printing, AJP deposition, and intermediate processing, including cleaning, post-curing, drying, photonic sintering, and electrical connection; and (4) final cleaning and post-curing. (5) Image of the fabricated rigid–elastomer–rigid lattice containing the embedded Au conductor.

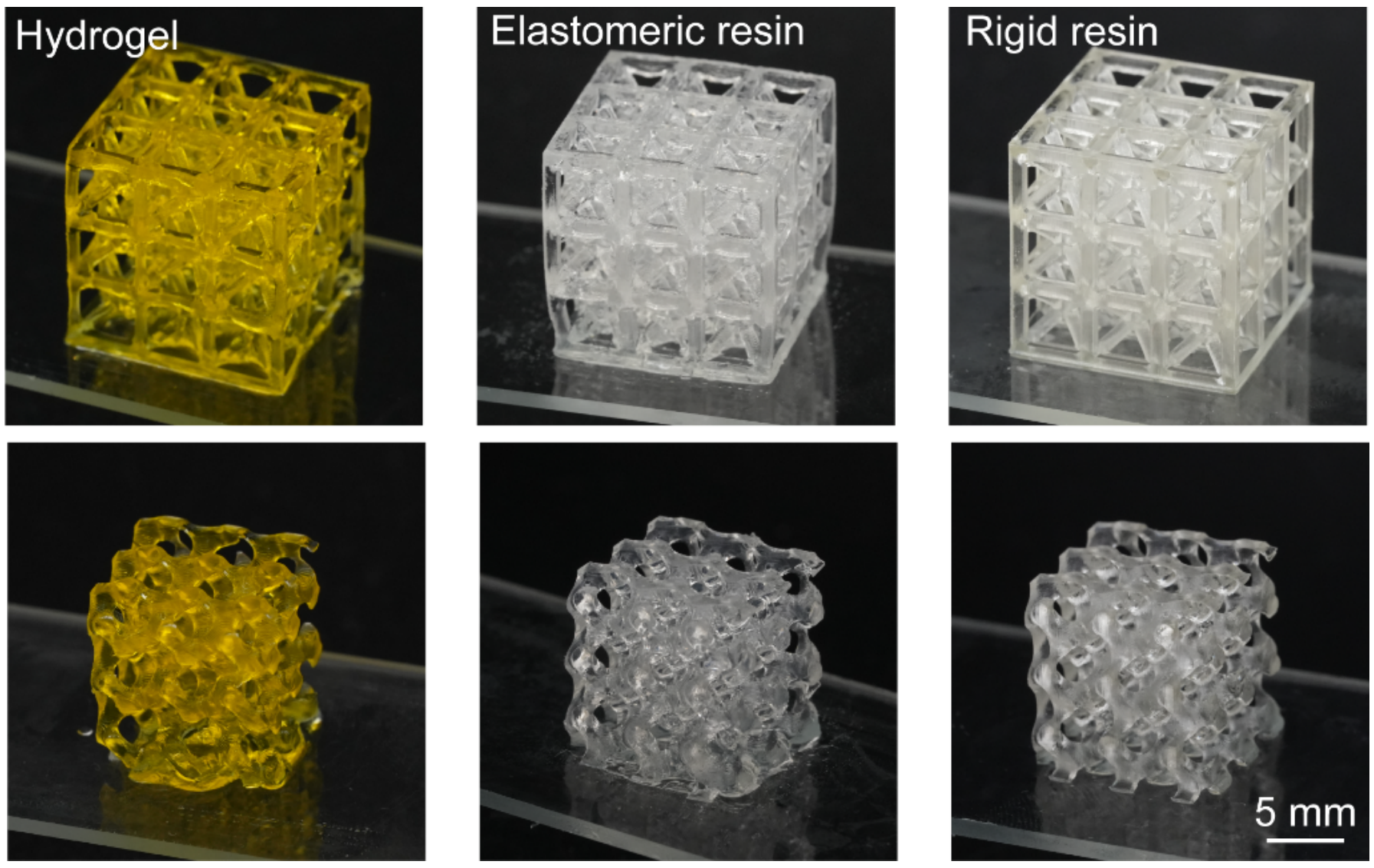

**Figure S2.** Images of two lattice geometries fabricated by LCD printing using hydrogel, elastomeric resin, and rigid resin.

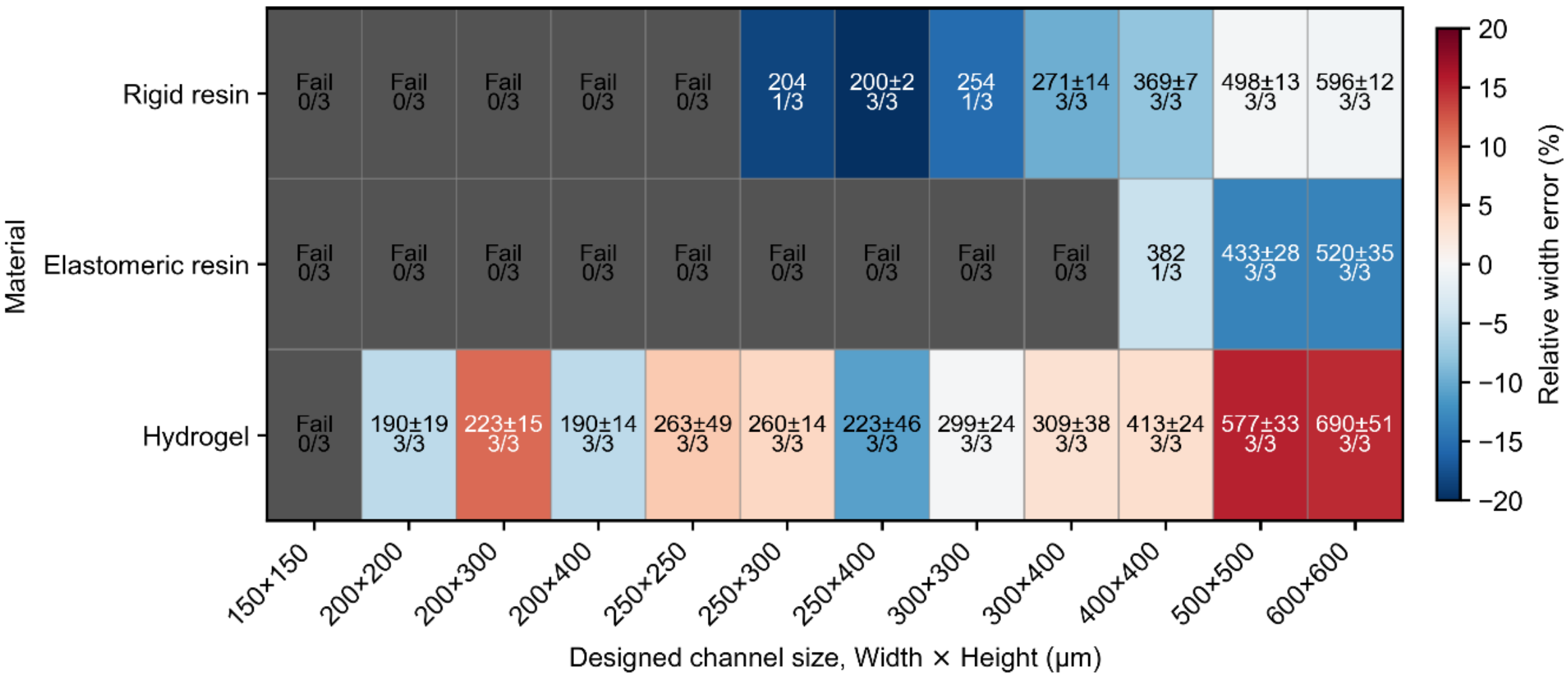

**Figure S3.** Printability and dimensional fidelity of directly LCD-printed channels in rigid, elastomeric, and hydrogel matrices. Twelve channel designs with different widths and heights were evaluated using three independently printed specimens for each material–design combination. Each cell reports the measured channel width and the number of successfully opened channels. Values are presented as mean ± SD when two or more channels were successfully opened; a single value is reported when only one of three specimens was successfully opened. Gray cells indicate that all three specimens failed to form an open channel. The color scale represents the relative width error with negative and positive values indicating channels narrower and wider than the designed width, respectively.

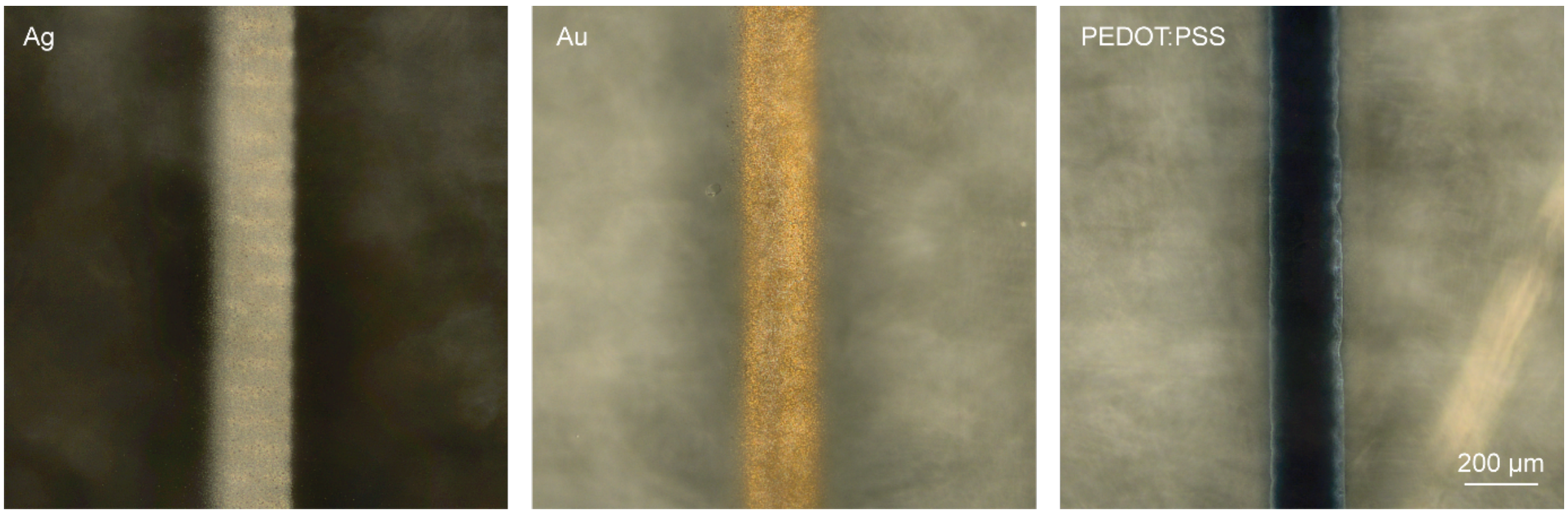

**Figure S4.** Representative dark-field optical images of AJP-printed Ag, Au, and PEDOT:PSS conductive filaments embedded within LCD-printed rigid matrix materials.

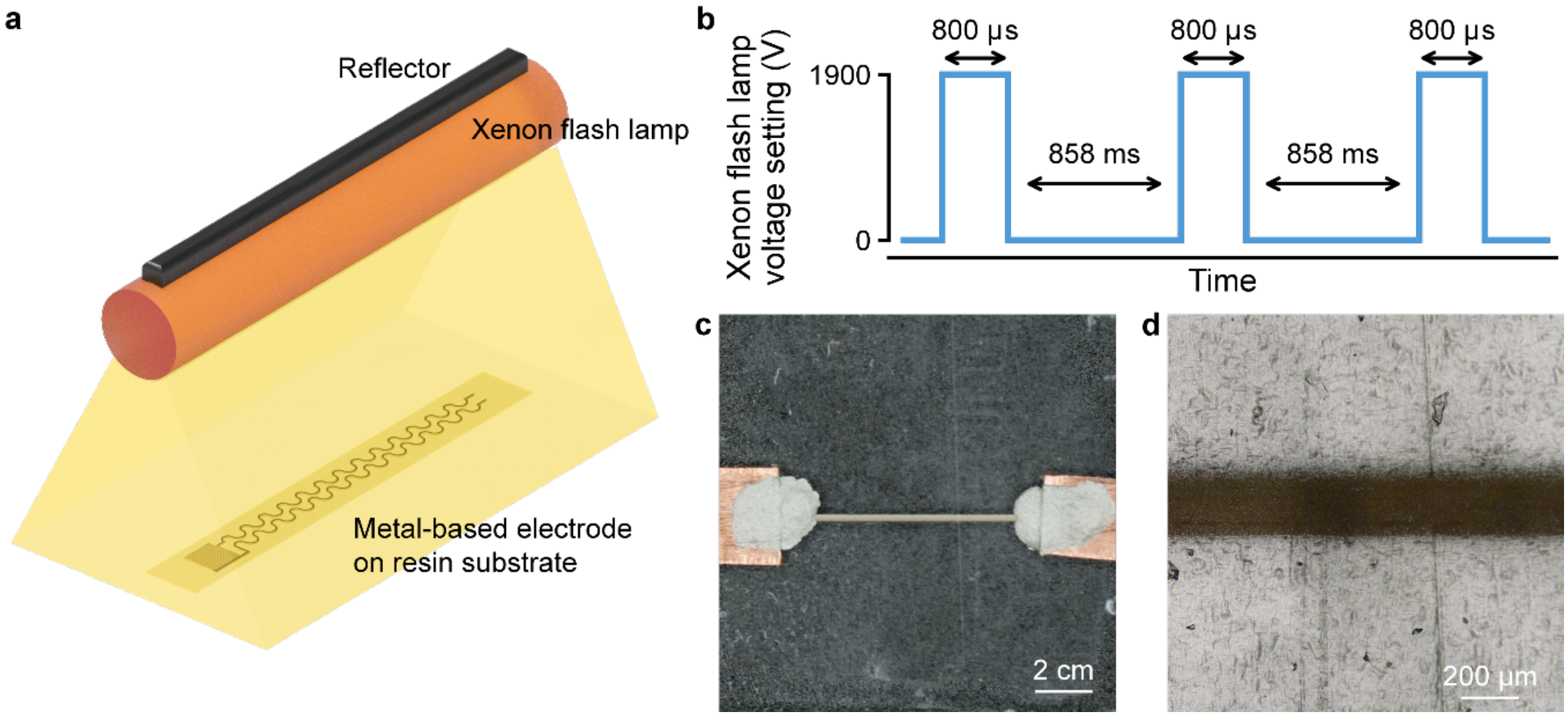

**Figure S5.** Photonic flash sintering of AJP-printed metal-based electrodes on rigid resin substrates. a) Schematic of photonic flash sintering using a xenon flash lamp. b) Programmed voltage pulse sequence used for sintering. c) Image and d) optical micrograph of an AJP-printed Ag electrode after photonic flash sintering, showing no visible damage to the LCD-printed rigid resin substrate.

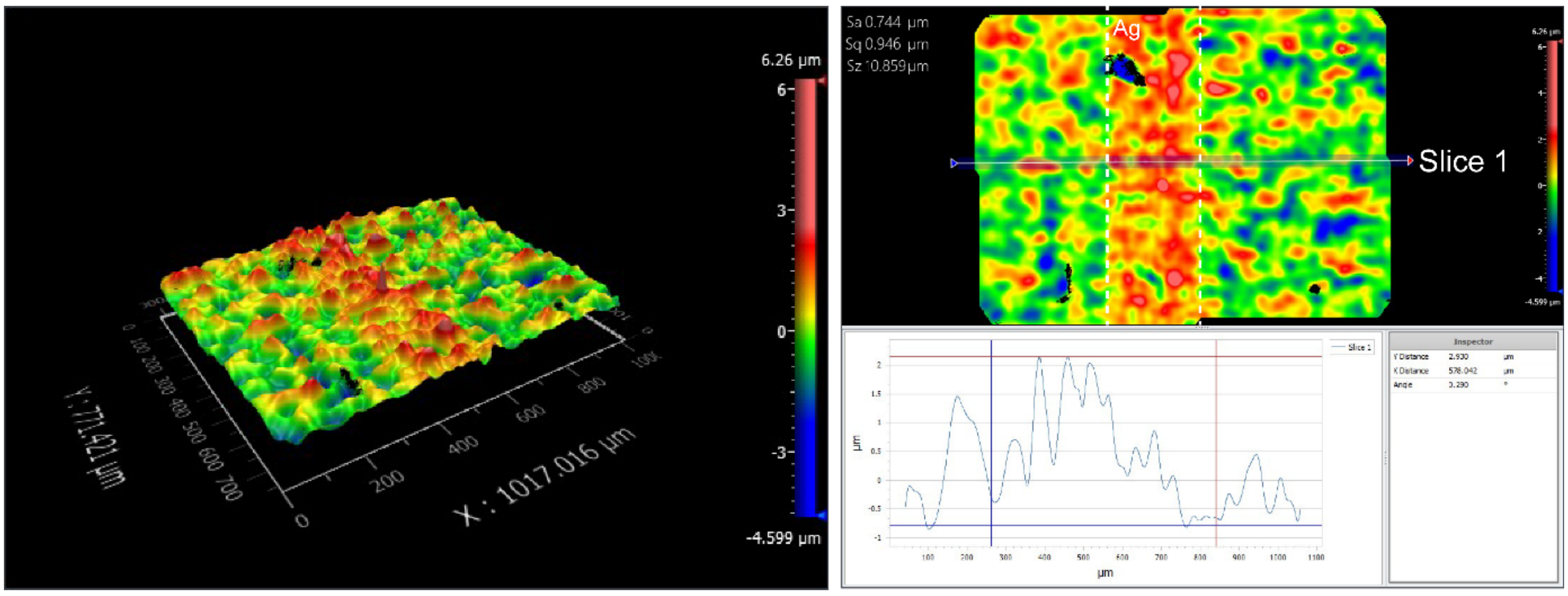

**Figure S6.** Representative optical profilometry analysis of an AJP-printed Ag electrode on an LCD-printed rigid resin substrate. The images show the 3D surface topography (left), 2D height map (upper right), and corresponding cross-sectional profile along Slice 1 (lower right). The white dashed lines indicate the approximate boundaries of the Ag electrode.

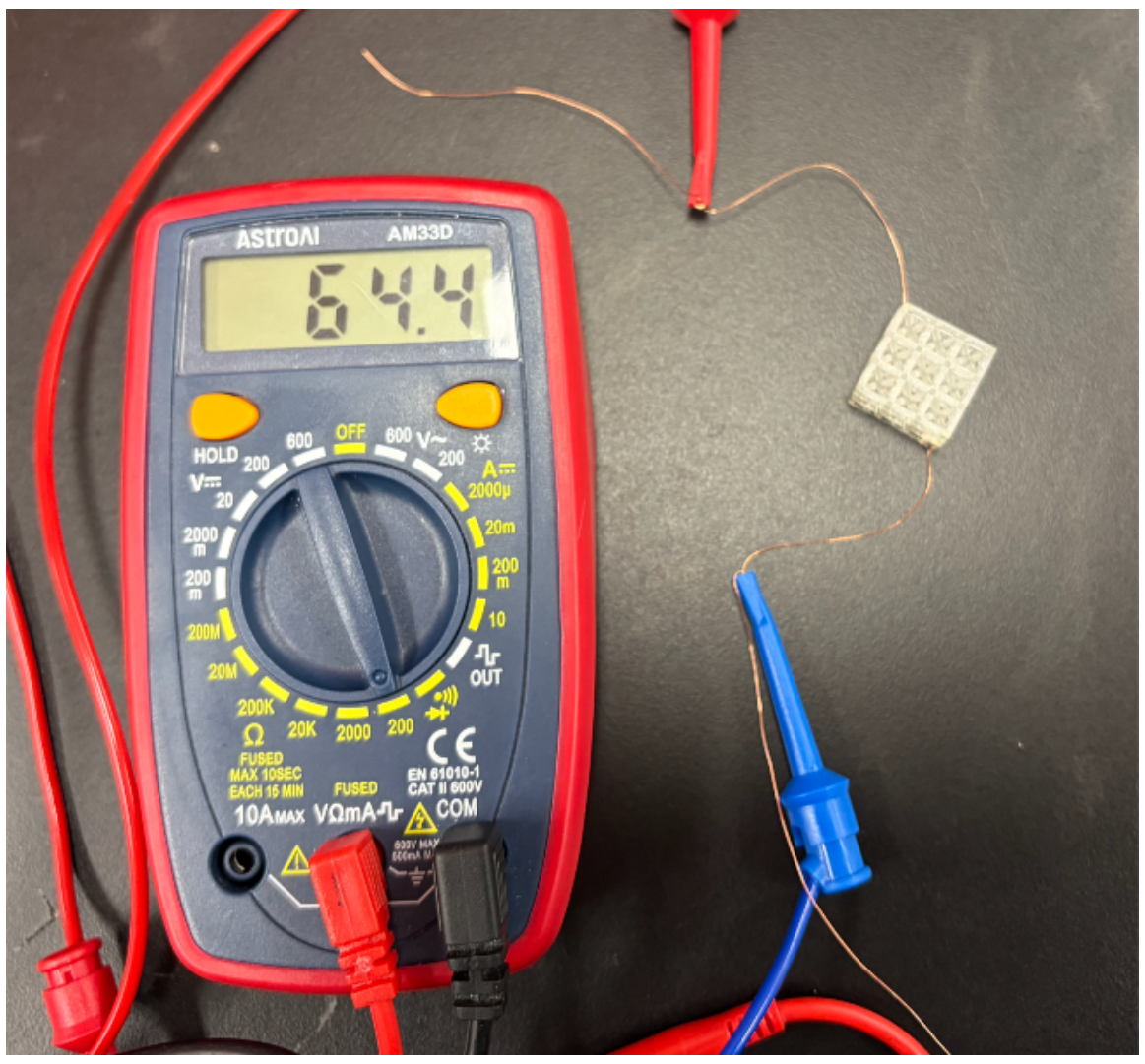

**Figure S7.** Electrical resistance measurement of an AJP-printed Ag electrode embedded within an LCD-printed rigid–elastomeric–rigid lattice. A resistance of 64.4 Ω was measured across the embedded electrode using a digital multimeter.

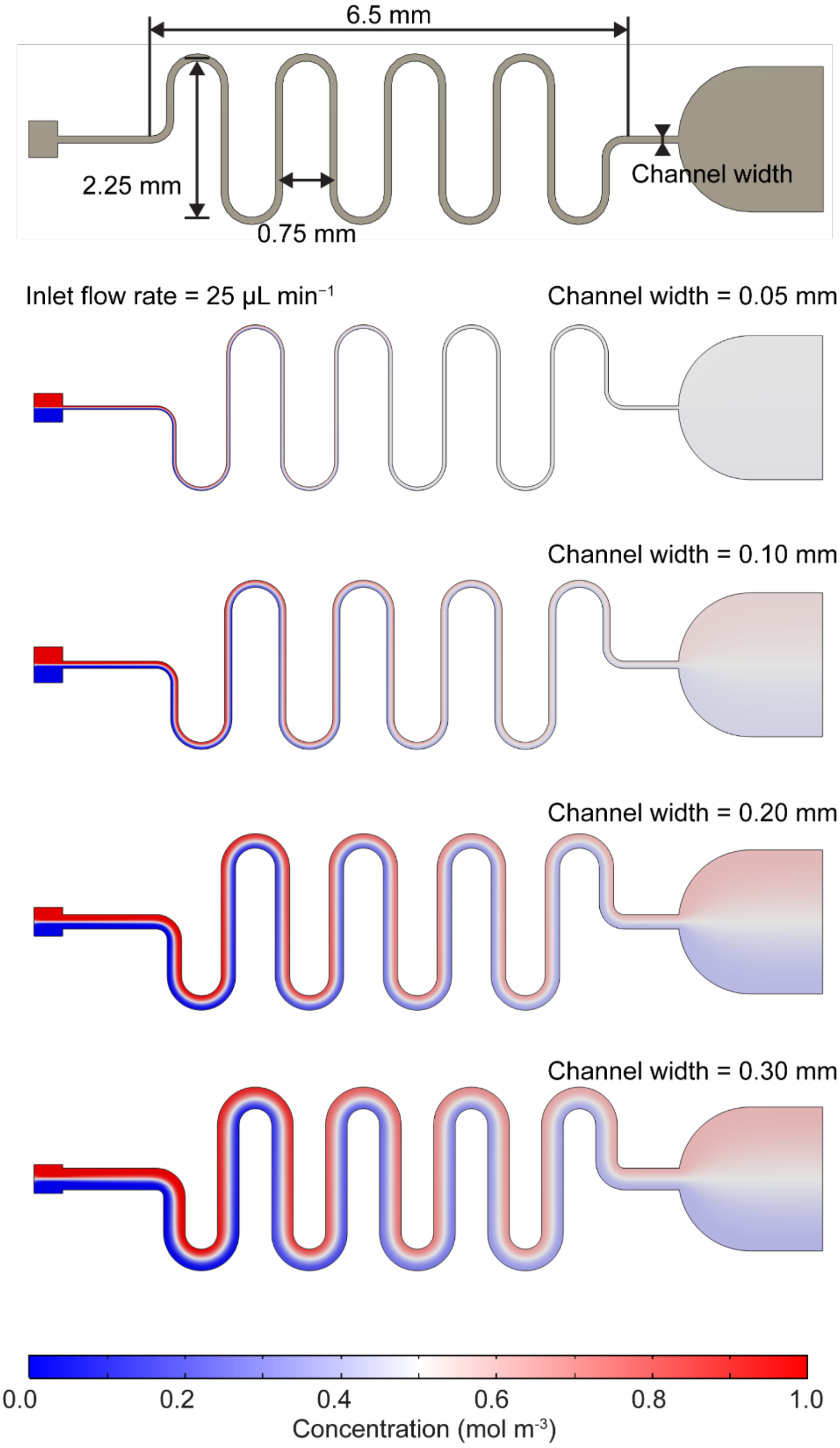

**Figure S8.** Microfluidic mixer geometry and CFD simulation of concentration distributions at different channel widths. The top panel shows the dimensions of the serpentine mixer. The bottom panels show the simulated concentration distributions for channel widths of 50, 100, 200, and 300 μm (top to bottom) at an inlet flow rate of 25 μL min$^{-1}$ through each inlet. The two inlet concentrations were 0 and 1 mol m$^{-3}$, as indicated by the color scale.

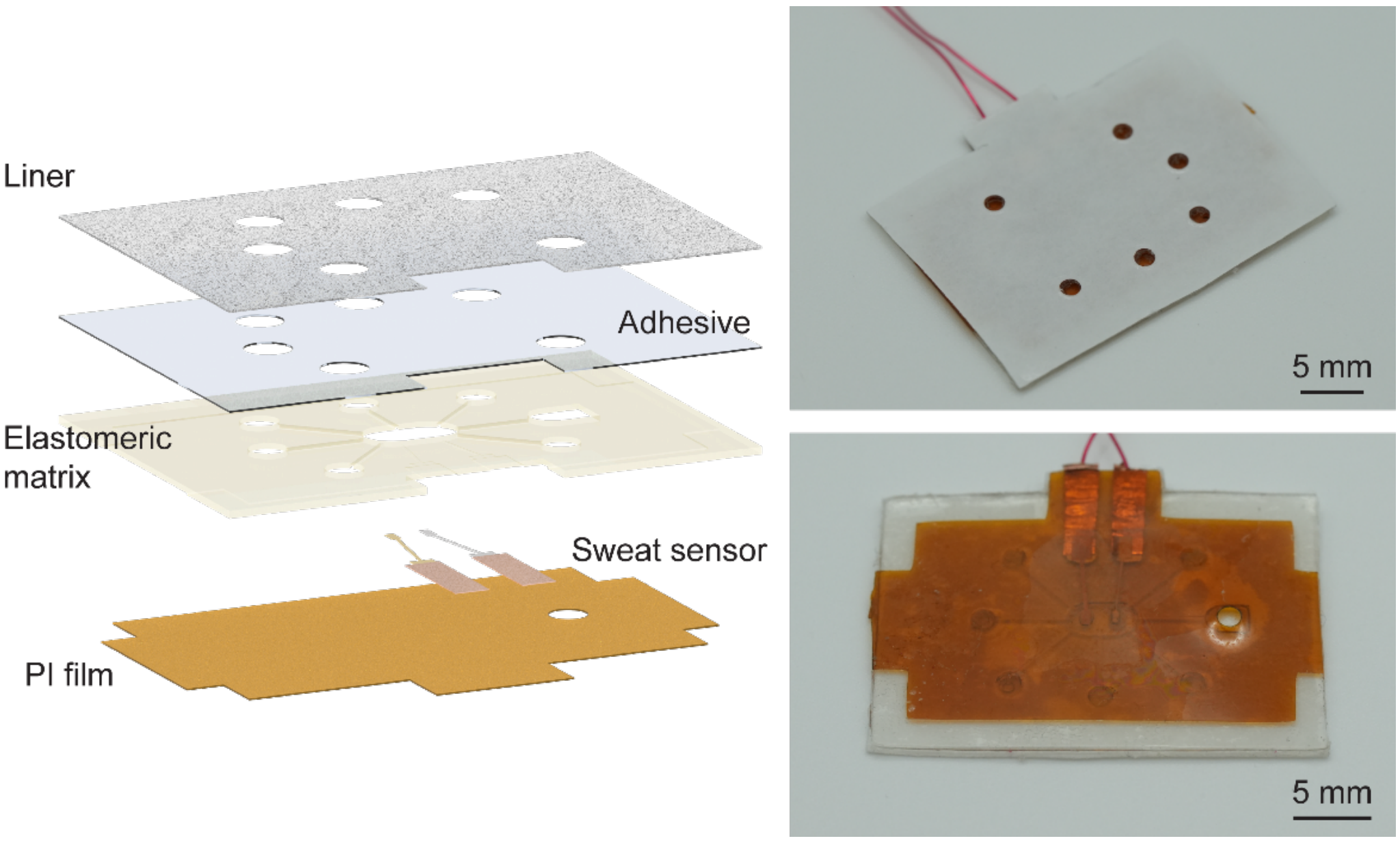

**Figure S9.** Schematic and images of wearable sweat sensor.

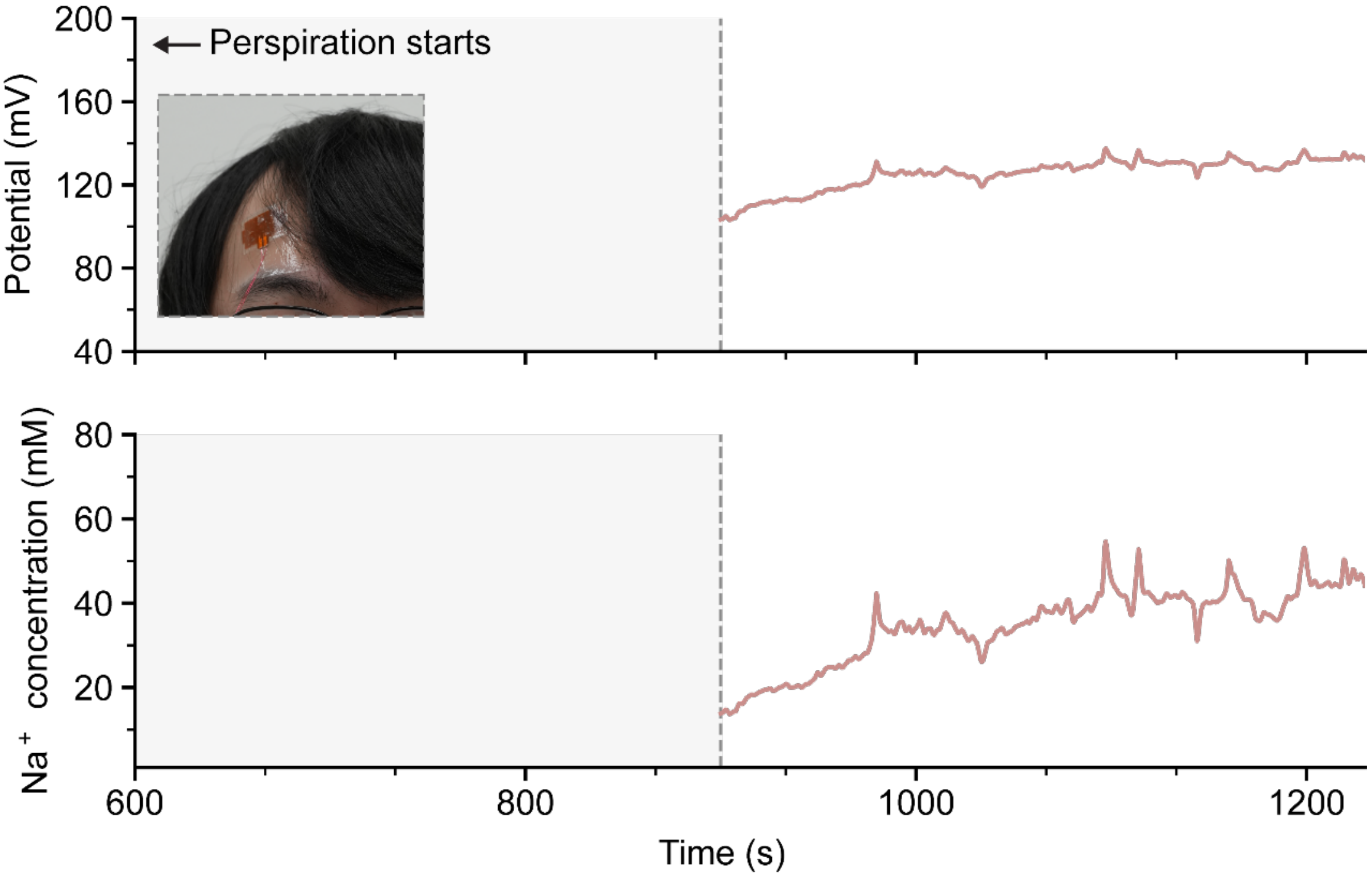

**Figure S10.** In situ sweat sensing using the wearable sensor attached to a participant’s forehead. The upper and lower plots show the measured potential and the corresponding $Na^+$ concentration calculated from the calibration curve, respectively. The shaded region represents the interval between the onset of perspiration and the arrival of sweat at the sensing chamber. The inserted image shows the on-body testing setup.

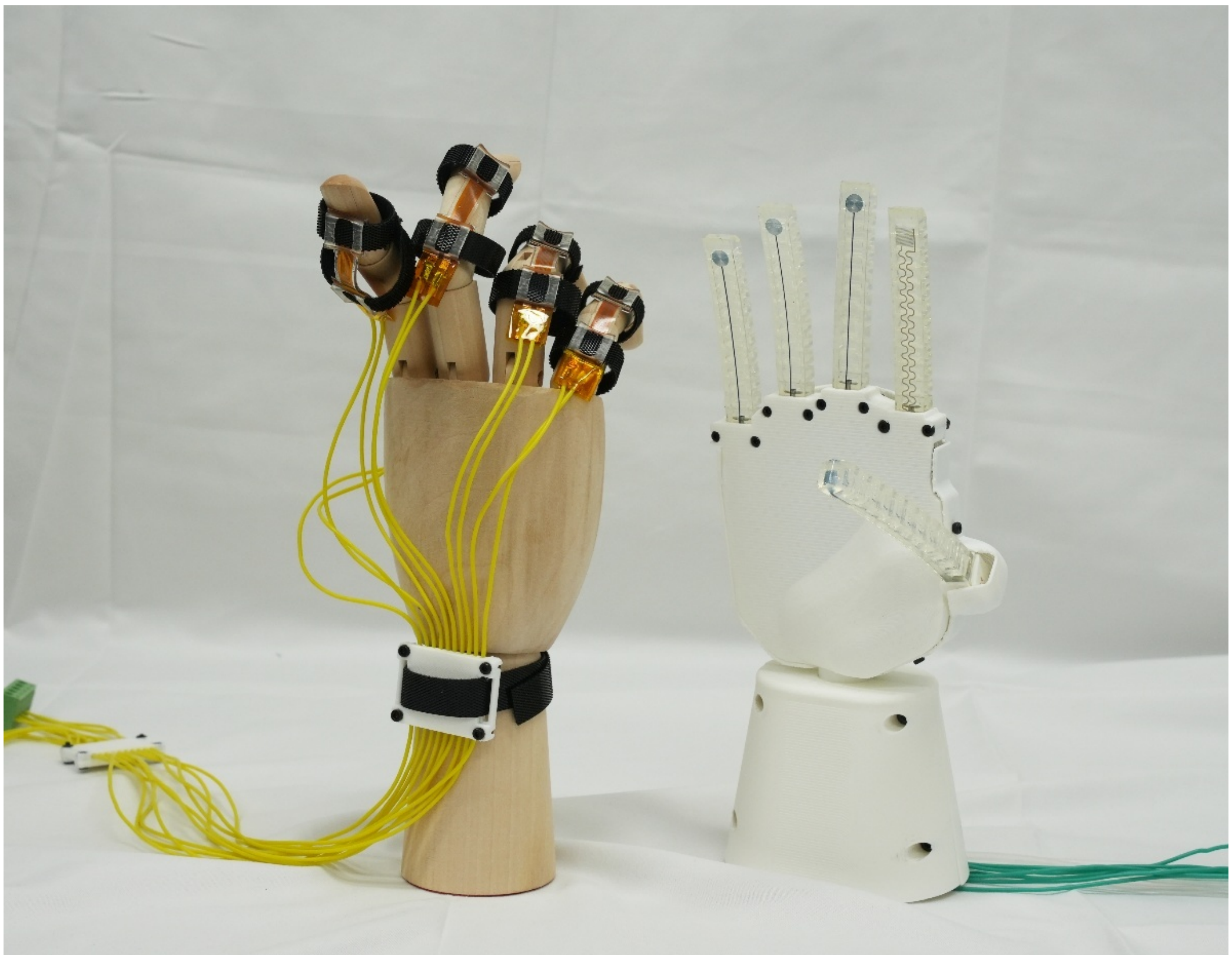

**Figure S11.** Image of wearable bending sensors and robotic hands with embedded sensors.

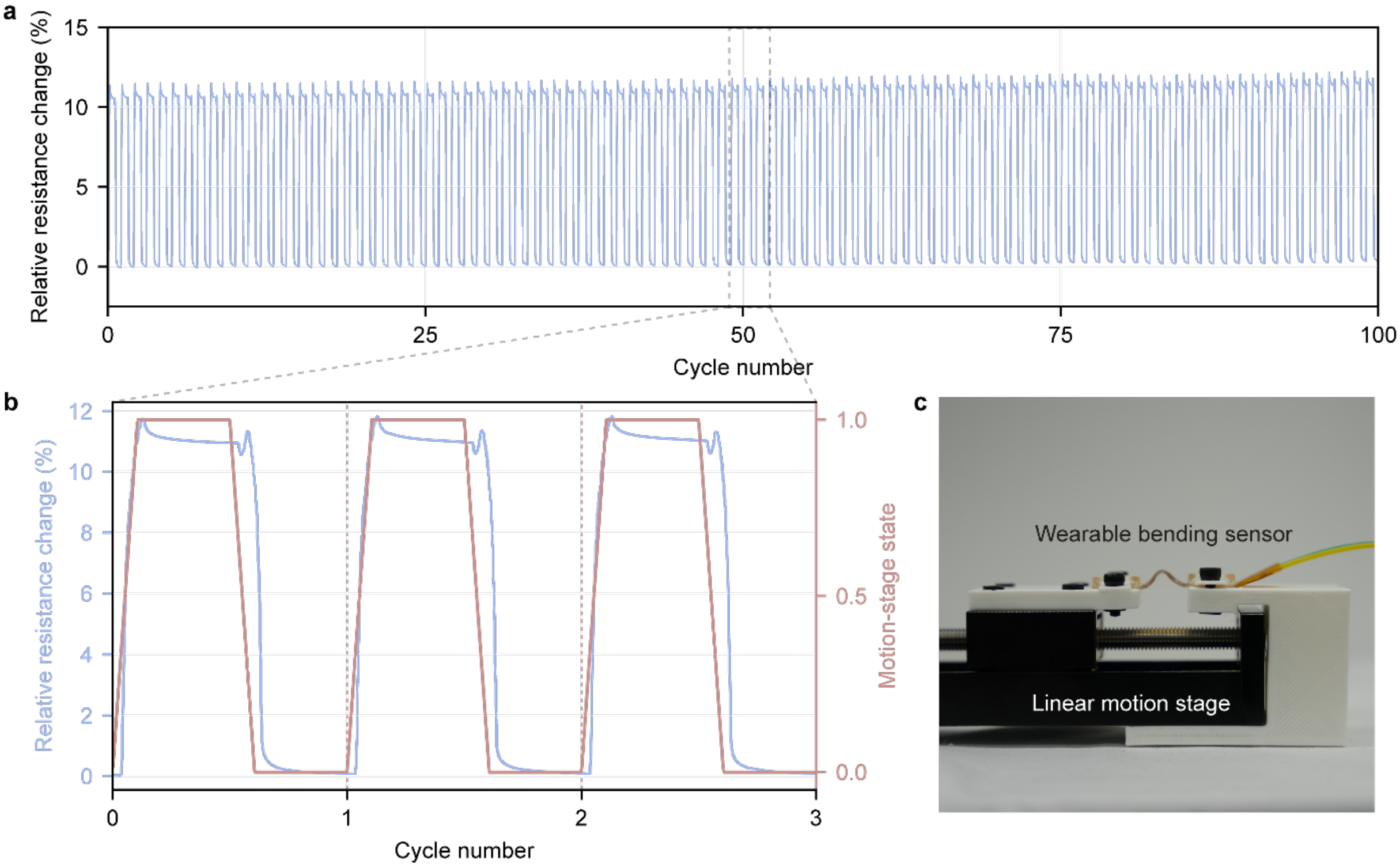

**Figure S12.** Cyclic bending stability of the wearable bending sensor. a) Relative resistance changes over 100 bending cycles. b) Enlarged view of three representative cycles, together with the programmed motion-stage state. c) Image of the cyclic bending test setup comprising the wearable bending sensor and a linear motion stage.

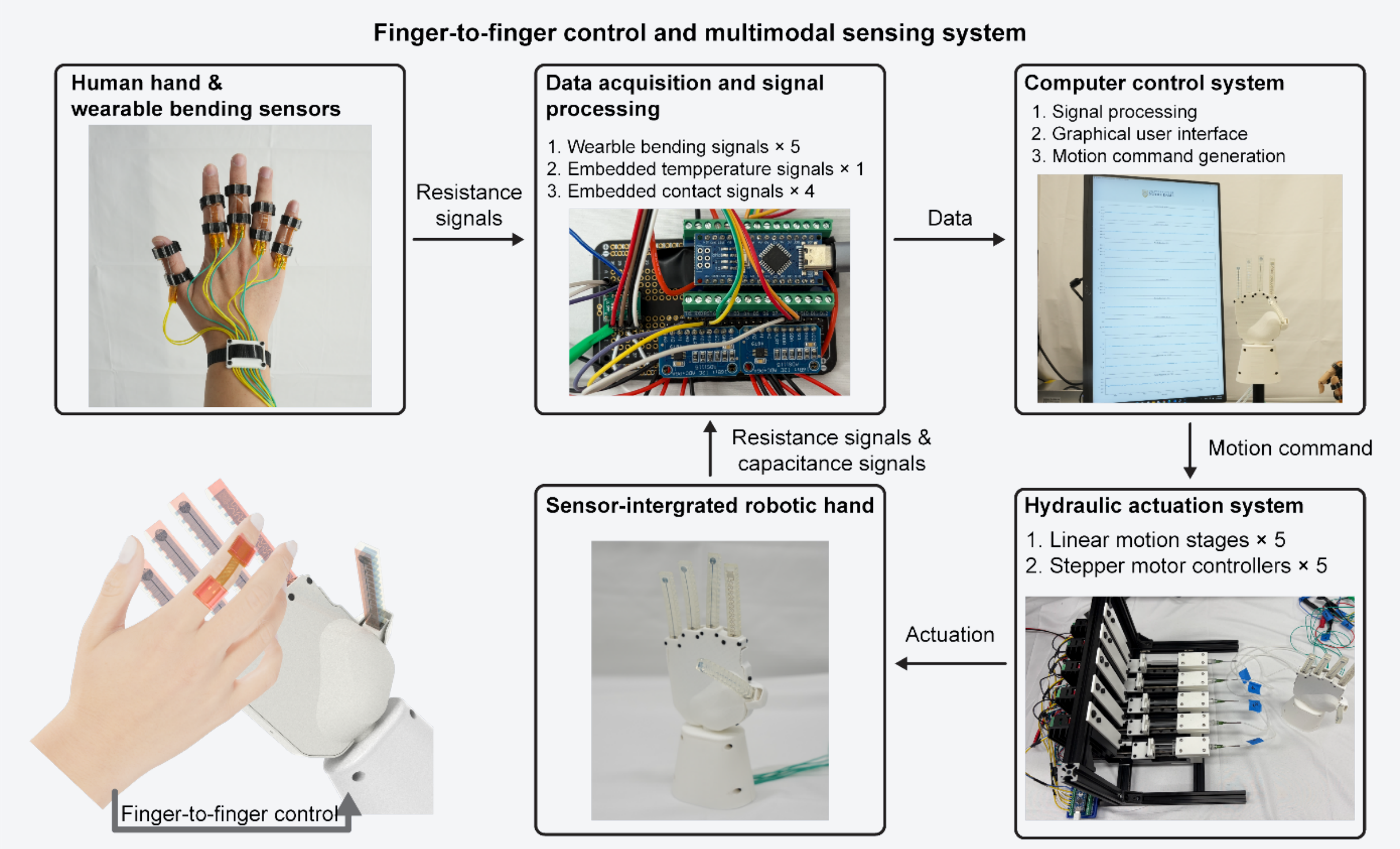

**Figure S13.** Finger-to-finger control and multimodal sensing system. Resistive signals from five wearable bending sensors are acquired and processed by the data-acquisition system and transmitted to the computer-based control system. The processed signals are converted into motion commands that independently control five hydraulic syringe pumps, thereby actuating the corresponding fingers of the robotic hand. One embedded temperature sensor and four embedded contact sensors provide resistive and capacitive signals, respectively, for real-time multimodal monitoring.

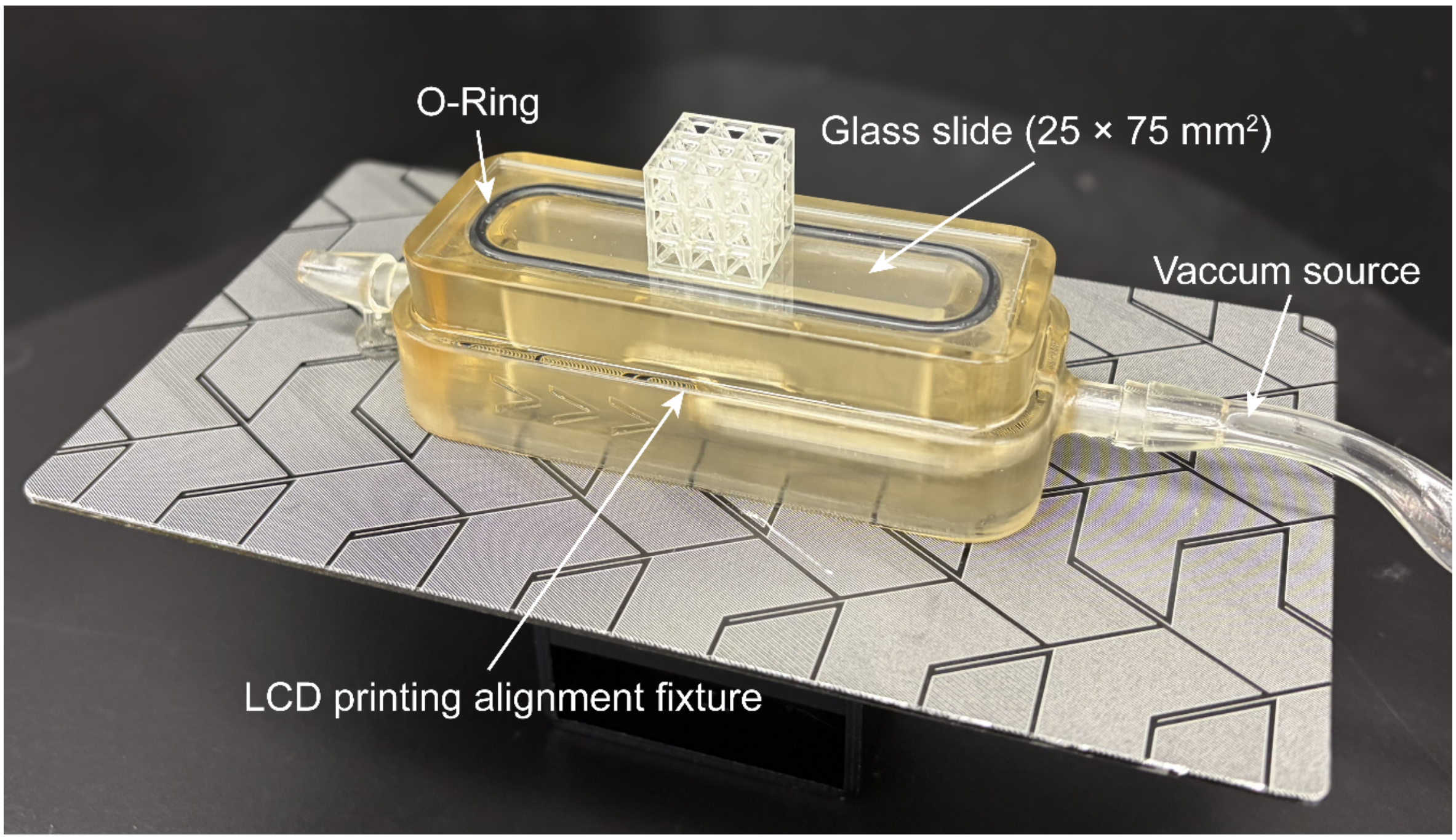

**Figure S14.** Vacuum-assisted alignment fixture for LCD printing. Image of the custom fixture used to position and secure a glass slide (25 × 75 $mm^2$) during LCD printing. The O-ring forms an airtight seal, allowing the applied vacuum to hold the glass slide in place for alignment with the LCD pattern.

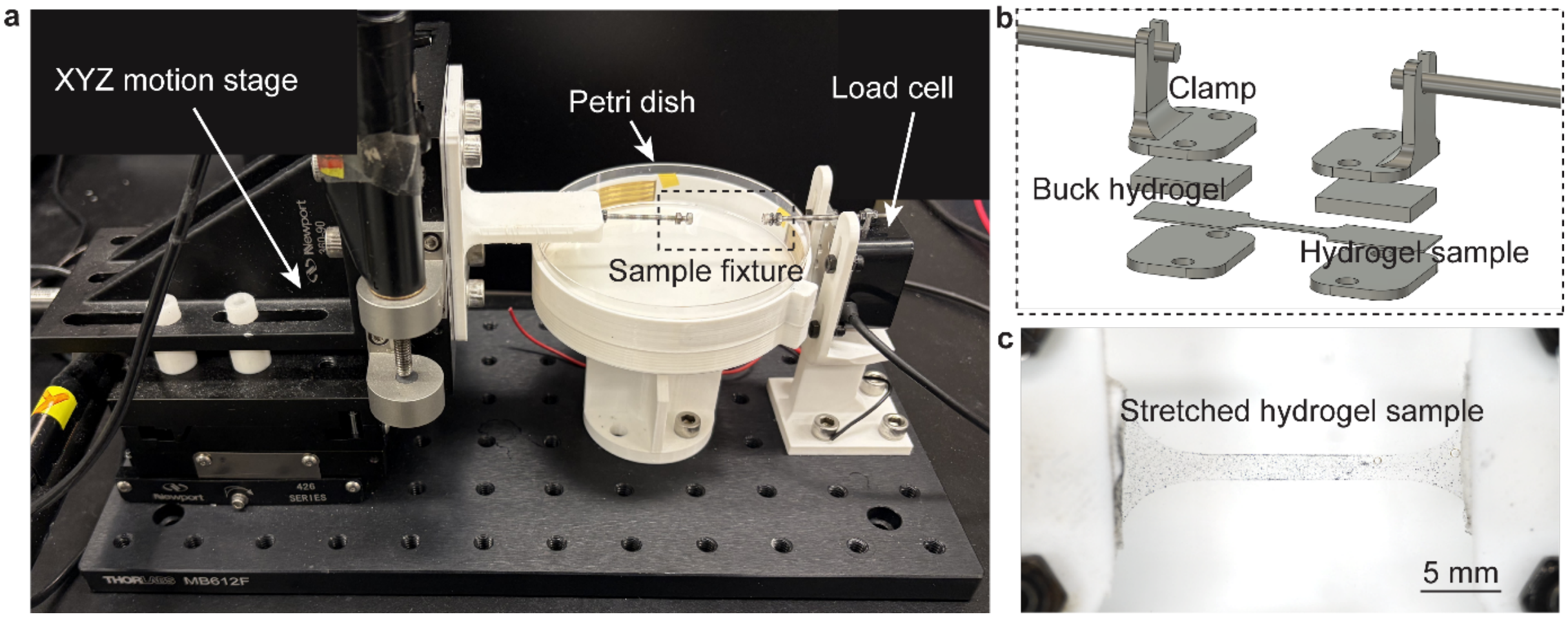

**Figure S15.** Underwater tensile testing of hydrogel samples. a) Image of the custom tensile-testing platform used to characterize hydrogel samples immersed in water. b) The sample was secured between the clamps using 1.5-mm-thick polyethyleneimine–poly(acrylic acid) (PEI–PAA, PEA) hydrogel buffer layers, which improved gripping, distributed the clamping force, and reduced grip-induced damage. The PEA hydrogel was prepared following a previously reported method[1]. Briefly, an aqueous precursor containing 20 wt% acrylic acid, PEI at 25 mol% relative to acrylic acid, 0.1 mol% poly(ethylene glycol) dimethacrylate relative to acrylic acid, and 0.5 wt% lithium phenyl-2,4,6-trimethylbenzoylphosphinate was UV-polymerized to form the PEA hydrogel. c) Image of a hydrogel sample under tensile deformation.

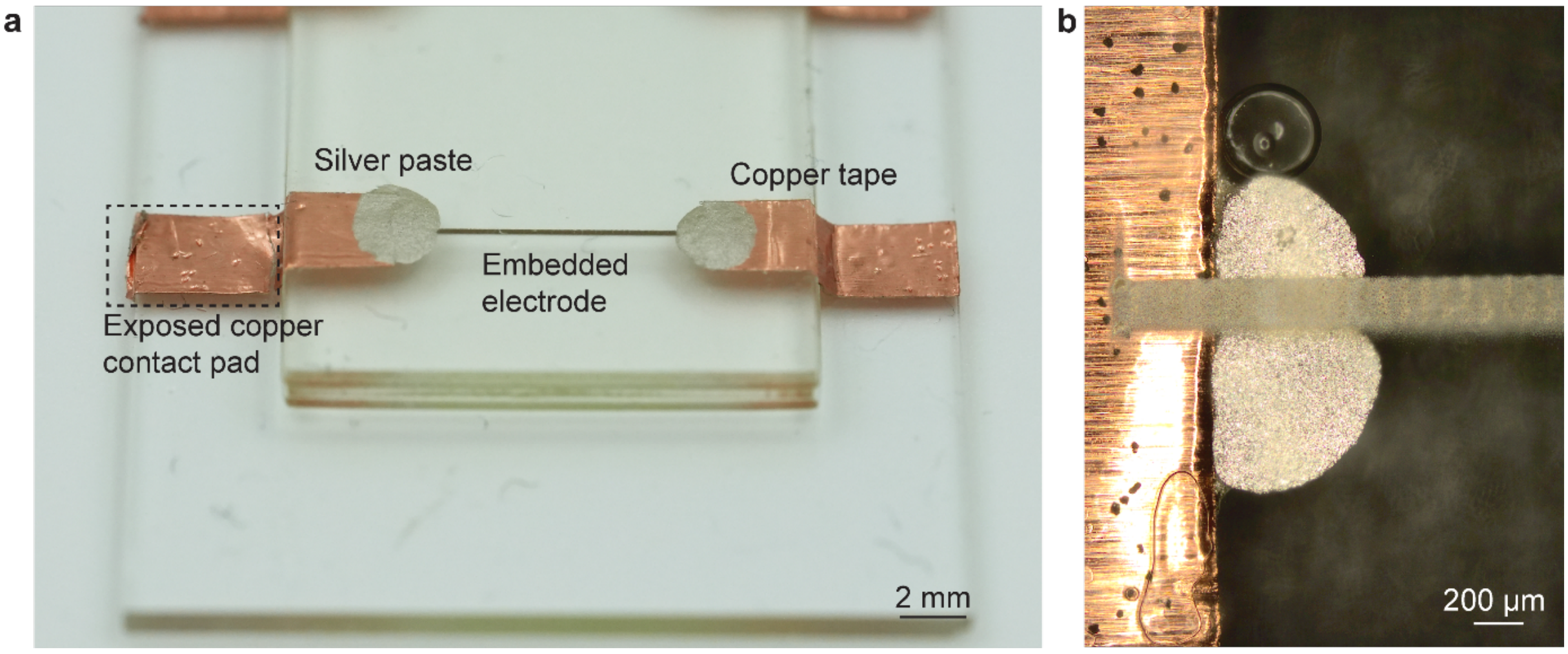

**Figure S16.** Electrical connection between embedded electrodes and external instruments. a) AJP-printed electrodes were connected to copper tape using silver paste to improve electrical conductivity and mechanical stability at the junction. The inner portion of the copper tape was embedded within the printed matrix, while the outer portion remained exposed to serve as a contact pad for connection to external measurement or power equipment. b) The dark field optical image shows the electrode–silver paste–copper tape interface.

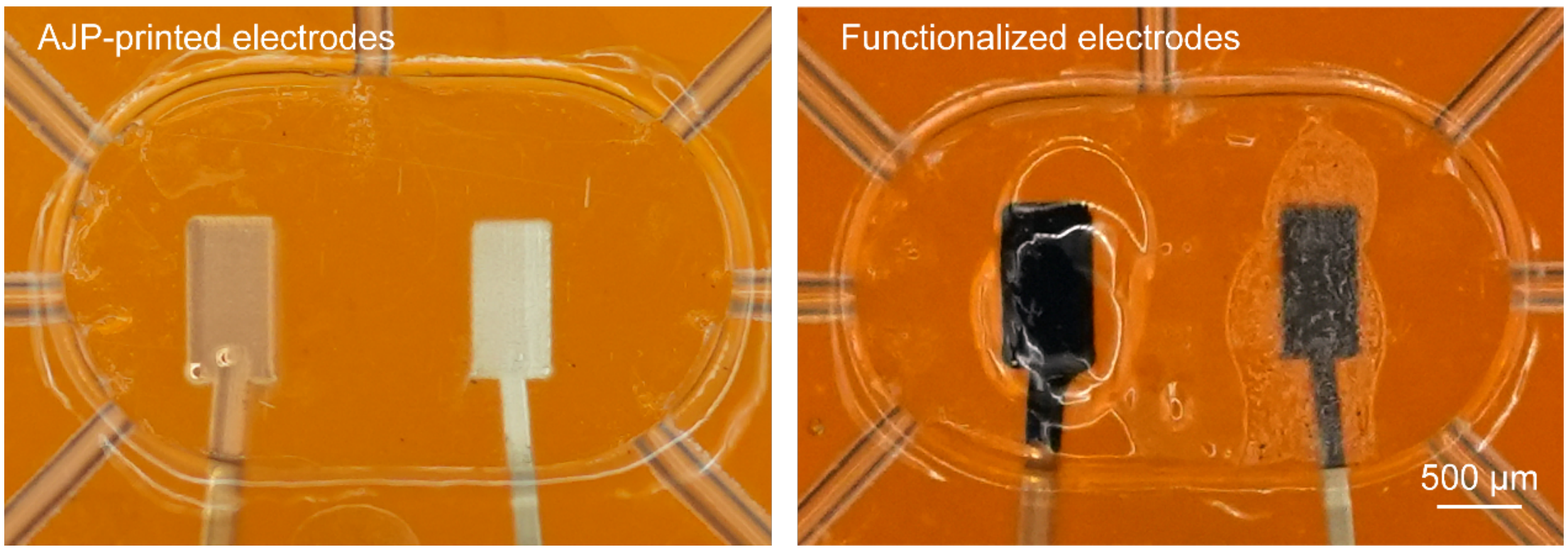

**Figure S17.** Representative AJP-printed and functionalized electrodes for sweat sensing. Optical images of representative Au working and Ag reference electrodes after AJP printing (left) and of a separate electrode set after surface functionalization (right).

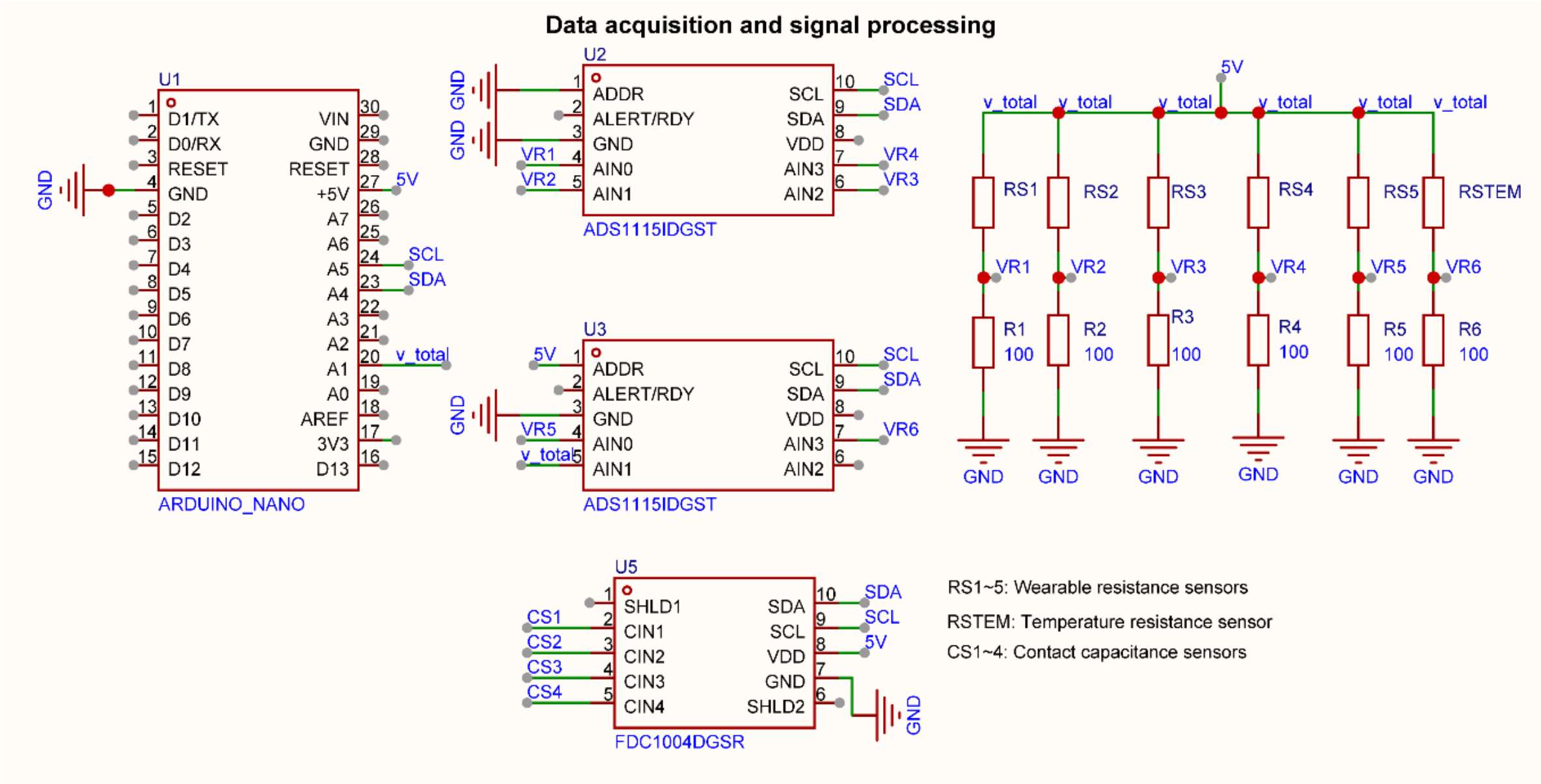

**Figure S18.** Circuit diagram for multimodal sensor data acquisition**.** Resistance signals from five wearable bending sensors (RS1–RS5) and one embedded temperature sensor (RTEMP) were measured through voltage-divider circuits using two ADS1115 analog-to-digital converters. Capacitance signals from four embedded contact sensors (CS1–CS4) were acquired using an FDC1004 capacitance-to-digital converter. The sensor modules communicated with an Arduino Nano through the $I^2C$ interface.

**Table S1.** LCD printing parameters

| Printing parameters | Rigid resin | Elastomeric resin | Hydrogel resin |
| --- | --- | --- | --- |
| Layer height (μm) | 50, 100 | 50, 100 | 100 |
| Bottom layer count | 2 | 2 | 2 |
| Exposure time | 5, 8 | 14,15 | 60 |
| Bottom exposure time | 45 | 70 | 80 |
| Transition layer count | 5 | 5 | 5 |

**Table S2.** AJP printing parameters

| Inks | Sheath gas flow rate (sccm) | Carrier gas flow rate (sccm) | Printing Speed (mm) | Nozzle inner diameter (μm) | Printer bed temperature (°C) |
| --- | --- | --- | --- | --- | --- |
| Ag nanoparticle inks | 25 | 5–8 | 2 | 234 | 30 |
| Au nanoparticle inks | 25 | 5–8 | 2 | 234 | 30 |
| PEDOT:PSS inks | 20–60 | 15–25 | 2 | 234, 335 | 50 |
| Salt-based sacrificial inks | 15–75 | 5–25 | 1.2 | 234, 335 | 75 |
| Gelatin-based sacrificial inks | 50 | 12–18 | 1.2 | 335 | 23 |

# Reference

1. X. Li, J. Wang, Y. Guo, et al., “Non-Swelling Polyelectrolyte Complex Hydrogels with Tissue-Matchable Mechanical Properties for Versatile Wet Wound Closure,” *Composites Part B: Engineering* 279 (2024): 111456. https://doi.org/10.1016/j.compositesb.2024.111456.